\documentclass[10pt,twocolumn,letterpaper]{article}

\PassOptionsToPackage{capitalize,noabbrev}{cleveref}
\usepackage[pagenumbers]{cvpr} 

\usepackage[utf8]{inputenc}
\usepackage[T1]{fontenc}
\usepackage{url}
\usepackage{booktabs}
\usepackage{amsfonts}
\usepackage{nicefrac}
\usepackage{microtype}
\usepackage{xcolor}
\usepackage{colortbl}
\definecolor{tablered}{rgb}{1, 0.7, 0.7}
\definecolor{tableorange}{rgb}{1, 0.85, 0.7}
\definecolor{tableyellow}{rgb}{1, 1, 0.7}
\newcommand{\best}[1]{\cellcolor{tablered}#1}
\newcommand{\sbest}[1]{\cellcolor{tableorange}#1}

\usepackage{graphicx}
\usepackage{placeins}
\usepackage{multirow}
\usepackage{makecell}
\usepackage{xspace}
\definecolor{lightblue}{rgb}{0.21,0.49,0.74}
\newcommand{\paper}{\textit{CoRest}\xspace}

\usepackage{enumitem}
\setlist[itemize]{noitemsep,topsep=0pt,leftmargin=*}

\definecolor{teaserorange}{HTML}{ED7B18}
\definecolor{teaserteal}{HTML}{008E86}
\definecolor{teaserpurple}{HTML}{7952B3}

\usepackage{cuted}
\postCutedStrip{\vskip 8pt}

\AtEndPreamble{%
    \crefname{figure}{Fig.}{Figs.}%
    \Crefname{figure}{Fig.}{Figs.}%
}

\definecolor{cvprblue}{rgb}{0.21,0.49,0.74}
\usepackage[pagebackref,breaklinks,colorlinks,allcolors=cvprblue]{hyperref}

\def\confName{CVPR}
\def\confYear{2027}

\title{CoRest: Multi-View Image Restoration with Geometric Guidance}

\author{    Yu-Ju Tsai\thanks{Equal contribution} \quad 
        Lee Hsin-Ying\footnotemark[1] \quad
    Ming-Hsuan Yang 
    \\
    University of California, Merced \quad }

\begin{document}
\maketitle
\begin{strip}
\centering
    \includegraphics[width=0.93\textwidth]{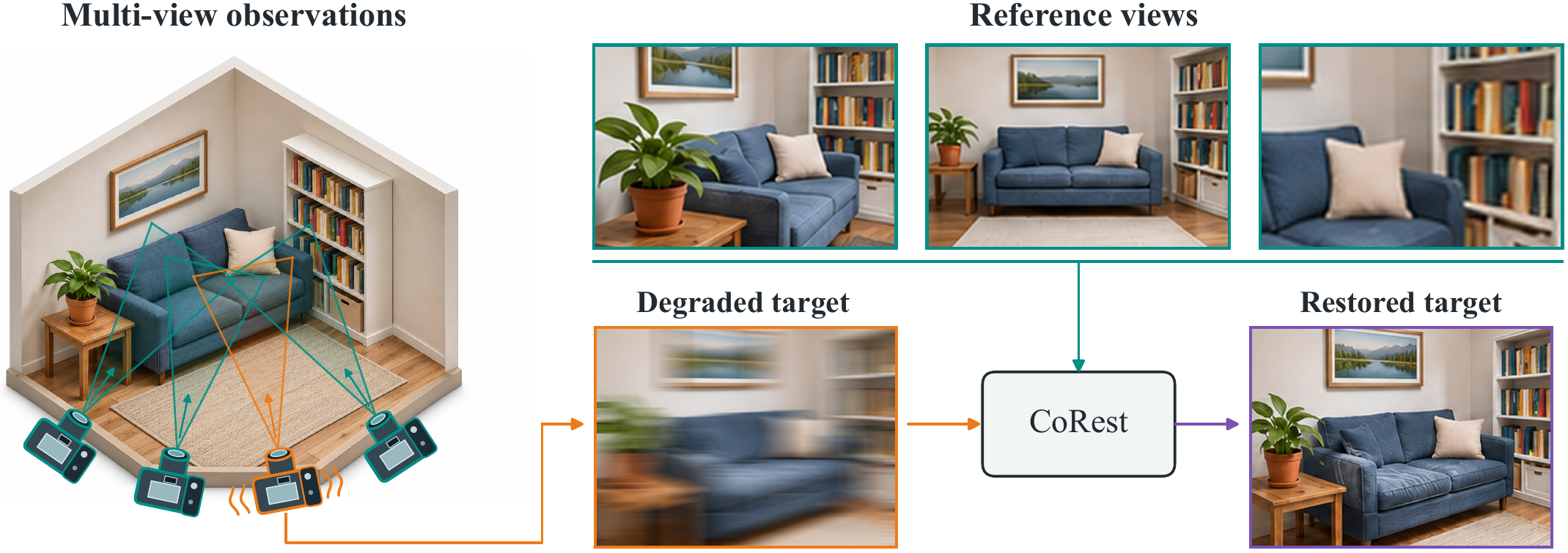}\par
    \captionsetup{hypcap=false}
    \captionof{figure}{\textbf{Restoration with same-scene references.} During multi-view capture, camera shake may blur some photographs while other viewpoints retain useful details. CoRest uses these same-scene observations as \textcolor{teaserteal}{references} to restore a \textcolor{teaserorange}{degraded target}. \textcolor{teaserpurple}{Restored outputs} can support subsequent targets, progressively improving the reference pool.}
    \captionsetup{hypcap=true}
    \label{fig:teaser}
\end{strip}

\begin{abstract}
Multi-view image collections often contain both sharp and degraded observations of the same scene. Restoring each image independently overlooks details visible in other views, while generative restoration may introduce plausible content that does not match the scene. Using complementary views is challenging because viewpoint changes, partial overlap, and varying image quality make useful reference content difficult to associate with the target. We propose \paper, a reference-conditioned restoration method that adapts a pretrained video generative model to recover degraded images using same-scene observations. During training, a frozen VGGT encoder associates target and reference regions. We use these associations to retrieve appearance features from the restoration model's conditioning pathway, providing geometric guidance. At inference, \paper restores targets using reference conditioning, without running VGGT. Restored views become references for subsequent targets, allowing the method to progressively update the available scene evidence. Experiments on DL3DV, ScanNet++, and ETH3D demonstrate strong perceptual restoration, and the restored images also improve consistency with depth predictions from clean images and increase feature-matching support, showing their utility beyond visual appearance.
\end{abstract}

\section{Introduction}
\label{sec:intro}

A collection of photographs often records the same scene with uneven image quality. Camera motion may blur some views while leaving nearby views sharp. Restoring each photograph independently~\cite{zamir2022restormer,chen2022simple,lin2024diffbir,tsai2024daefr} ignores a useful source of evidence: details obscured in the target may still be visible in another observation. This evidence is especially valuable for generative restoration. A model can produce plausible detail that differs from the observed scene, and such changes can also disrupt the correspondences used by downstream vision systems. Therefore, we study the restoration of a degraded target using reference images from other viewpoints of the same scene, as shown in \Cref{fig:teaser}.

Using multiple views introduces its own challenge. References differ from the target in viewpoint and visibility, and some may themselves be degraded. A useful feature may appear at a different location in another view or be absent altogether. Recent approaches demonstrate the potential of joint multi-view restoration: SIR-Diff~\cite{mao2025sir} restores sparse image sets, while GARD~\cite{kim2026gard} restores geometry-aware representations for image and geometry prediction. A central challenge is learning which reference regions provide useful evidence for a degraded target. Simply supplying more images does not make these associations explicit. We address this challenge by using geometric associations to guide how a restoration model learns from same-scene references.

To this end, we propose \paper, a reference-conditioned restoration method that adapts a pretrained video generative model to restore images using other views of the same scene~\cite{wan2025wan,jiang2025vace}. Video generative models learn to relate visual content across frames, providing a useful starting point for combining information across viewpoints. We present the degraded target and selected references as a sequence of scene views, with the target designated for restoration and the references providing scene context. The model is conditioned on these observed images to recover target details using evidence available in the references. We train lightweight low-rank adaptation (LoRA)~\cite{hu2022lora} modules to learn this restoration task while keeping the pretrained model weights frozen.

During training, we use a frozen VGGT encoder~\cite{wang2025vggt} to associate target regions with relevant reference regions. We use these associations to retrieve reference appearance features from the model's image-conditioning pathway. A learned adapter converts the retrieved features into an update to the target's image-conditioning features. Geometry therefore guides where to obtain reference evidence, while the evidence itself remains in the representation used by the restoration model.

During inference, \paper retains the learned LoRA parameters and reference conditioning, without running the VGGT retrieval branch. The adapted model uses the supplied reference images directly to restore the target. For scene restoration, we select references using image matches and process degraded targets sequentially, replacing each degraded image in the reference pool with its restored output. Later targets can thus draw on both original observations and previously restored views.

We mainly evaluate motion deblurring on DL3DV~\cite{ling2024dl3dv}, ScanNet++~\cite{yeshwanth2023scannetpp}, and ETH3D~\cite{schops2017multi}, reporting three degraded-view fractions separately. \paper achieves strong perceptual restoration across these datasets, and evaluations on DL3DV and ETH3D show that its outputs also improve depth consistency and feature-matching support over degraded inputs. Brightness and mixed-degradation experiments in the supplementary material further demonstrate the framework's applicability beyond motion blur. 

Our contributions are:
\begin{itemize}
    \item We propose \paper, a multi-view reference-based restoration framework that adapts a video generative prior using same-scene references.
    \item We introduce geometric guidance for LoRA training, enabling reference-conditioned restoration without using VGGT retrieval at inference.
    \item We evaluate \paper through extensive experiments and ablation studies, demonstrating state-of-the-art quantitative and qualitative performance and adaptability to different degradation types.
\end{itemize}

\section{Related Work}

\noindent \textbf{Multi-View and Reference-Based Image Restoration.}
Image restoration combines evidence in the input with learned priors about image appearance. Diffusion-based methods provide strong generative priors: DDRM~\cite{kawar2022ddrm} addresses linear inverse problems through posterior sampling, DPS~\cite{chungdiffusion} extends diffusion posterior sampling to more general noisy inverse problems, and DiffBIR~\cite{lin2024diffbir} combines degradation removal with generative reconstruction. Such priors help recover plausible detail. Additional observations can further constrain which detail belongs to the target scene.

Reference-based restoration explicitly transfers information from another image. In super-resolution, TTSR~\cite{yang2020ttsr} uses attention to transfer relevant textures, while C2-Matching~\cite{jiang2021c2matching} learns correspondences robust to geometric transformations and resolution differences. Video and multi-view restoration exploit related evidence through alignment and joint processing. RVRT~\cite{liang2022recurrent} combines recurrent propagation with guided deformable attention, and RCNet~\cite{luo2025rcnet} couples low-light enhancement with recurrent cross-view alignment and fusion. More recently, SIR-Diff~\cite{mao2025sir} jointly restores sparse image sets, and GARD~\cite{kim2026gard} restores geometry-aware representations for geometry prediction and RGB decoding. These approaches motivate using complementary observations while accounting for their misalignment and varying quality. \paper adopts a target-and-reference formulation and studies geometric retrieval as guidance for adapting a video generative prior.

\noindent \textbf{Geometric Guidance for Generative Models.}
Geometry can organize the generation of multiple views. MVDream~\cite{shi2024mvdream} combines camera embeddings with cross-view attention, SyncDreamer~\cite{liu2024syncdreamer} couples denoising states through 3D-aware feature attention, and CAT3D~\cite{gao2024cat3d} conditions on observed images and camera rays to synthesize views for reconstruction. In these methods, geometric structure helps coordinate the images produced during generation.

\begin{figure*}[t]
    \centering
    \includegraphics[width=\textwidth]{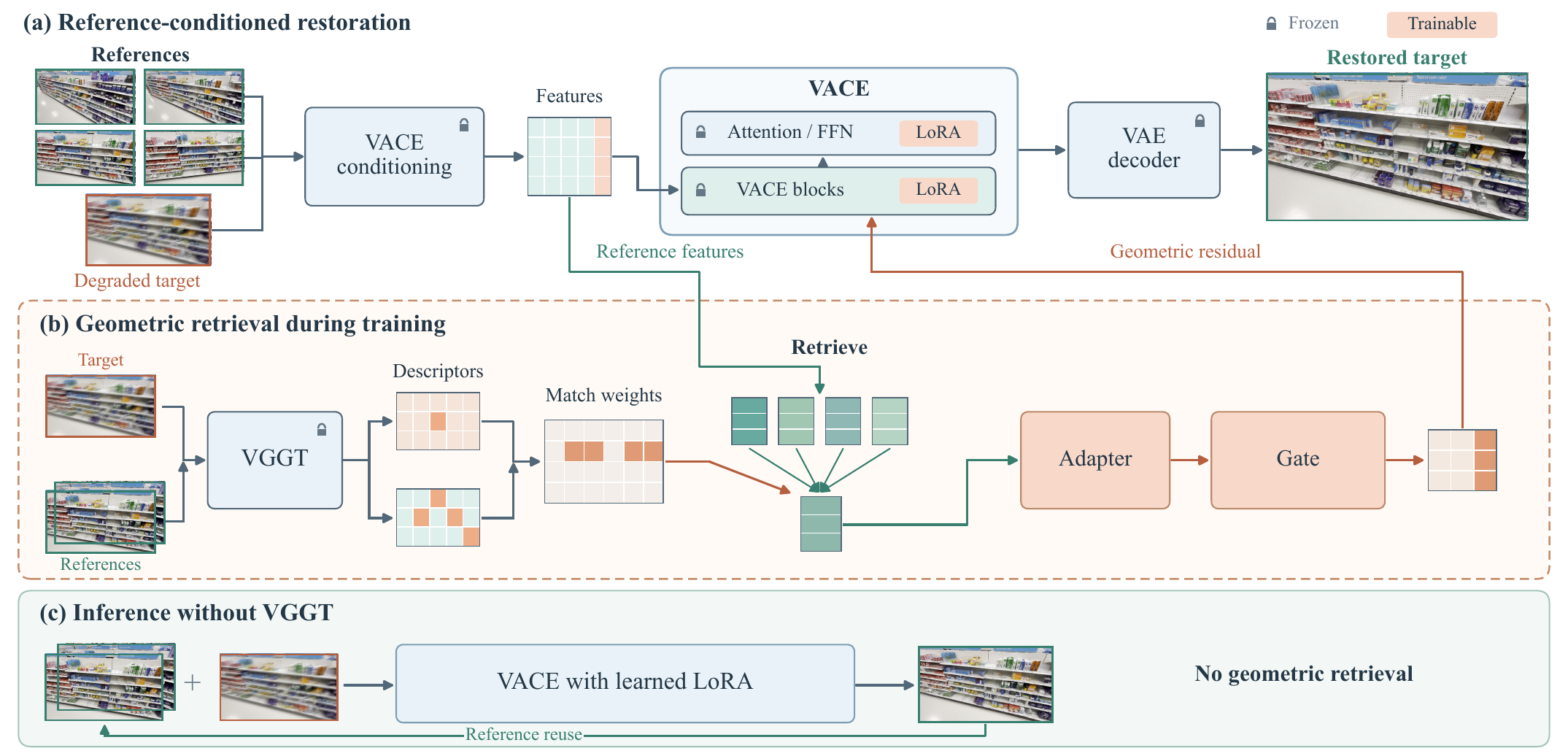}
    \caption{\textbf{CoRest overview.} (a) References and a degraded target condition VACE with LoRA. (b) During training, frozen VGGT descriptors select four tokens across all references for each target token. Their VACE features are aggregated, adapted, and weighted by confidence and a timestep gate before addition to each target control hint. Training uses flow matching and an auxiliary feature loss. (c) Inference retains LoRA and reference conditioning, omits VGGT, the adapter, and the gate, and reuses restored views.}
    \label{fig:method}
\end{figure*}

Learned representations provide another route for incorporating geometric information. DUSt3R~\cite{wang2024dust3r} predicts pointmaps from uncalibrated image pairs, and VGGT~\cite{wang2025vggt} predicts geometric attributes from image collections. Conversely, DIFT~\cite{tang2023dift} extracts correspondences from pretrained diffusion features, showing that generative representations can carry information about relationships between images. External representations can also guide what a generator learns. REPA~\cite{yu2025repa} aligns denoising features with pretrained image representations, VideoREPA~\cite{zhang2025videorepa} transfers spatiotemporal token relations, and Geometry Forcing~\cite{wu2026geometryforcing} aligns video diffusion features with geometric representations. \paper uses VGGT descriptors to associate target and reference regions, but retrieves appearance features from the restoration model's conditioning pathway rather than directly aligning the generator to VGGT features. We evaluate whether the resulting restoration benefit persists after explicit retrieval is removed.

\section{\paper}
\label{sec:method}

\paper adapts a video generative model to restore a degraded target using same-scene references, as shown in~\Cref{fig:method}. Geometric retrieval guides adaptation during training; inference retains the learned LoRA and reference conditioning without the retrieval branch.

\subsection{Reference-Conditioned Restoration}

Given a degraded target $\widetilde I$ and $R$ ordered same-scene reference images $\mathcal R=(I_1,\ldots,I_R)$, we predict a restored image $\widehat I$. References may differ in viewpoint and quality; the clean target $I$ supplies training supervision.

We use VACE~\cite{jiang2025vace}, an image-conditioned video generation framework built on Wan~\cite{wan2025wan}. Its conditioning pathway encodes observed images and supplies feature updates, called \emph{control hints}, to the generative backbone. We arrange the inputs as $[I_1,\ldots,I_R,\widetilde I]$, with target slot $T=R+1$. This sequence indexes viewpoints rather than consecutive video frames. A binary conditioning mask is one over the entire target view and zero over every reference view, identifying which view to restore while retaining the degraded image as conditioning. Each view is encoded independently by the variational autoencoder (VAE), avoiding temporal compression across views. VACE encodes the masked and complementary image components separately and combines their latents with the mask. Its conditioning patch embedding produces a spatial token grid. The model processes all views jointly, and we retain the decoded target output $\widehat I$.

We adapt the pretrained model for reference-conditioned restoration through low-rank adaptation (LoRA)~\cite{hu2022lora}, learning weight updates while keeping the pretrained parameters frozen. The learned updates adapt the video generative prior to restoration, while reference conditioning provides scene-specific evidence during both training and inference.

\subsection{Geometrically Guided Adaptation}
\label{sec:vggt_retrieval}

Our training-time branch jointly encodes the observed references $\mathcal R$ and degraded target $\widetilde I$ with frozen VGGT~\cite{wang2025vggt}. VGGT descriptors identify corresponding regions, and we retrieve their VACE appearance features to guide restoration. Thus, geometry determines the associations while the retrieved content stays in the restoration model's feature space. The associations use learned VGGT descriptors, without camera poses or explicit depth maps. VGGT receives only the observed inputs, never the clean target.

\noindent \textbf{Cross-view retrieval.}
Let $r\in\{1,\ldots,R\}$ index references and $v\in\{1,\ldots,R,T\}$ index all views. For view $v$, $f_v$ and $g_v$ are VGGT feature maps after within-view and cross-view attention at an intermediate layer. We bilinearly resample their difference to the VACE token grid using $\mathcal B$, then apply per-token $\ell_2$ normalization. At spatial position $i$, the resulting descriptor is $d_{v,i}=\operatorname{Normalize}([\mathcal B(g_v-f_v)]_i)$. For target position $i$ and reference position $j$, their cosine similarity is $s_{i,rj}=d_{T,i}^{\top}d_{r,j}$. Let $\mathcal N_K(i)$ contain the $K$ reference index pairs $(r,j)$ with highest similarity across all references. For $(r,j)\in\mathcal N_K(i)$, we define normalized weights $a_{i,rj}$ with temperature $\tau>0$ and aggregate reference features $C_{r,j}$ from the frozen VACE conditioning patch embedding into $V_i$:
\begin{equation}
 \begin{aligned}
 a_{i,rj}&=\frac{\exp(s_{i,rj}/\tau)}
 {\sum_{(r',j')\in\mathcal N_K(i)}\exp(s_{i,r'j'}/\tau)},\\
 V_i&=\sum_{(r,j)\in\mathcal N_K(i)}a_{i,rj}C_{r,j}.
 \end{aligned}
\end{equation}
Only VGGT descriptors are resampled; VACE appearance features remain on their native grid. $K$ counts retrieved tokens, not reference images.

\noindent \textbf{Injecting reference evidence.}
An adapter $A$, comprising layer normalization and a multilayer perceptron (MLP) with two linear layers, maps $V_i$ to the control-hint feature space. At diffusion timestep $t$, a separate MLP defines the scalar gate $q(t)=\tanh(\operatorname{MLP}(t/1000))$. Training applies inverted dropout with probability $p$: a scalar $b\sim\operatorname{Bernoulli}(1-p)$ is sampled per example and shared across target tokens. Let $c_i$ denote match confidence, with similarity threshold $\theta$ and temperature $\tau_c>0$. The target correction $\Delta_i(t)$ is
\begin{equation}
 \begin{aligned}
 c_i&=\operatorname{sigmoid}\!\left(
 \frac{\max_{r,j}s_{i,rj}-\theta}{\tau_c}\right),\\
 \Delta_i(t)&=\frac{b}{1-p}\,q(t)c_i A(V_i).
 \end{aligned}
\end{equation}
The maximum ranges over all reference tokens. We place $\Delta_i(t)$ at target positions and zeros at reference positions to form the sequence-shaped residual $\Delta(t)$. Let $H_\ell$ denote the ordinary VACE control hint supplied to backbone block $\ell$. We modify each hint before its addition to the backbone:
\begin{equation}
 H_\ell\leftarrow H_\ell+\Delta(t).
\end{equation}
The same residual augments all control hints only at target positions. Confidence attenuates weak matches, while the timestep gate controls the correction across noise levels. Dropping retrieval exposes the model to training examples without this correction while keeping ordinary reference conditioning active.

\subsection{Training Objective}

Let $\phi$ collect the trainable LoRA, adapter, and gate parameters; all pretrained parameters remain frozen. Let $z_0$ be the VAE latent sequence of clean training views, including target $I$, and let $\epsilon$ be standard Gaussian noise of the same shape. At scheduler noise level $\sigma_t$, we construct $z_t=(1-\sigma_t)z_0+\sigma_t\epsilon$. The model predicts velocity $v_\phi(z_t,t;\mathcal R,\widetilde I)$, conditioned on the observed images and the training-time retrieval residual. Subscript $T$ selects the target slot. Let $w(t)$ be the scheduler weight, and let $\mathbb E$ average over training samples, noise, timesteps, and retrieval dropout. With $\operatorname{MSE}$ averaging squared error over target latent elements, flow matching minimizes
\begin{equation}
 \mathcal L_{\mathrm{FM}}=
 \mathbb E\!\left[w(t)\operatorname{MSE}\!\left(
 v_{\phi,T}(z_t,t;\mathcal R,\widetilde I),
 (\epsilon-z_0)_T\right)\right].
\end{equation}
This loss jointly trains LoRA, the adapter, and the gate, allowing the restoration model to learn while receiving geometrically retrieved evidence. Clean latents define supervision, not observed conditioning inputs.

An auxiliary loss trains the retrieved correction to move degraded-target features toward clean-target features. Let $C_i^{\mathrm{deg}}$ and $C_i^{\mathrm{clean}}$ be target patch features obtained by conditioning on $\widetilde I$ and $I$, respectively, with the same frozen VACE embedding. For this auxiliary loss, these features and confidences $c_i$ are constants; gradients flow through $\Delta_i(t)$ to the adapter and gate, but not to LoRA. Using Smooth L1 loss $\rho_{0.1}$ with beta 0.1, averaged over feature channels, we define
\begin{equation}
 \mathcal L_{\mathrm{ret}}=
 \frac{\sum_i c_i\,\rho_{0.1}\!\left(
 C_i^{\mathrm{deg}}+\Delta_i(t)-C_i^{\mathrm{clean}}\right)}
 {\max(\sum_i c_i,10^{-6})}.
\end{equation}
Sums cover all target tokens across the minibatch, with batch indices omitted. This loss requires no additional spatial mask because all target tokens are supervised; the VACE conditioning mask remains unchanged. The loss supervises the actual gated residual, including dropout. The total objective is $\mathcal L=\mathcal L_{\mathrm{FM}}+0.1\mathcal L_{\mathrm{ret}}$; hyperparameters are given in the supplementary material.

\subsection{Inference and Scene Restoration}

Inference retains LoRA and reference conditioning, omitting VGGT, the adapter, and the gate. Given a scene and a supplied list of degraded views, we use OmniGlue~\cite{jiang2024omniglue} to select reference images and restore each target once. Match counts score target--reference pairs, with reduced scores between two unrestored degraded views. We choose the remaining target with the largest sum of positive scores and its $R$ highest-scoring references, ordered by increasing score. Its restored output replaces the degraded input in the reference pool, and we recompute its pairwise scores before selecting the next target. The process ends when all identified degraded views have been restored.

\begin{table*}[tp]
\centering\scriptsize
\setlength{\tabcolsep}{3pt}
\caption{\textbf{Motion-blur restoration on three datasets.} Scores average degraded targets only; fractions denote their proportion among scene views, not blur strength. Colors indicate \protect\colorbox{tablered}{first} and \protect\colorbox{tableorange}{second} place among eight methods per dataset and fraction. Degraded input is an unranked reference. \paper uses no VGGT at inference. $^{*}$ denotes our SIR-Diff reproduction. DreamSim is $100(1-\mathrm{distance})$.}
\label{tab:result-restore}
\resizebox{\textwidth}{!}{%
\begin{tabular}{clcccccccccccc}
\toprule
\multirow{2}{*}{Fraction} & \multirow{2}{*}{Method} & \multicolumn{4}{c}{DL3DV} & \multicolumn{4}{c}{ScanNet++} & \multicolumn{4}{c}{ETH3D} \\
\cmidrule(lr){3-6}\cmidrule(lr){7-10}\cmidrule(lr){11-14}
 & & LPIPS$\downarrow$ & DreamSim$\uparrow$ & NIQE$\downarrow$ & MUSIQ$\uparrow$ & LPIPS$\downarrow$ & DreamSim$\uparrow$ & NIQE$\downarrow$ & MUSIQ$\uparrow$ & LPIPS$\downarrow$ & DreamSim$\uparrow$ & NIQE$\downarrow$ & MUSIQ$\uparrow$ \\
\midrule
\multirow{9}{*}{25\%} & Degraded input & 0.541 & 68.33 & 6.067 & 19.00 & 0.403 & 71.67 & 5.967 & 19.64 & 0.458 & 74.21 & 5.588 & 24.95 \\
\cmidrule{2-14}
 & NAFNet & 0.495 & 73.48 & 5.361 & 27.18 & 0.395 & 76.14 & 5.524 & 25.19 & 0.424 & 78.76 & 5.126 & 32.64 \\
 & MoCE-IR & 0.504 & 72.63 & 5.636 & 24.99 & \best{0.390} & 75.47 & 5.632 & 24.39 & 0.438 & 76.90 & 5.421 & 29.69 \\
 & R2R & 0.506 & 74.32 & 5.675 & 24.85 & \sbest{0.391} & \sbest{78.77} & 5.587 & 24.78 & 0.435 & 79.62 & 5.337 & 30.98 \\
\cmidrule{2-14}
 & VRT & 0.526 & 71.55 & 5.111 & 24.15 & 0.407 & 67.93 & 4.907 & 21.46 & 0.466 & 71.97 & 4.768 & 28.23 \\
 & BSSTNet & 0.518 & 73.94 & 5.482 & 24.65 & 0.410 & 73.35 & 5.269 & 22.18 & 0.463 & 74.44 & 5.144 & 28.76 \\
 & SIR-Diff$^{*}$ & 0.509 & 76.22 & 6.469 & 26.56 & 0.404 & 75.82 & 5.870 & 24.45 & 0.430 & 80.69 & 5.864 & 34.29 \\
 & GARD & \sbest{0.479} & \sbest{85.47} & \sbest{3.273} & \sbest{57.23} & 0.448 & 76.58 & \best{3.545} & \sbest{57.70} & \sbest{0.414} & \sbest{86.18} & \best{3.246} & \sbest{61.38} \\
\cmidrule{2-14}
 & \paper & \best{0.347} & \best{95.45} & \best{3.150} & \best{71.18} & 0.445 & \best{83.03} & \sbest{4.124} & \best{69.84} & \best{0.282} & \best{96.61} & \sbest{3.726} & \best{72.21} \\
\midrule
\multirow{9}{*}{50\%} & Degraded input & 0.546 & 67.56 & 6.054 & 18.72 & 0.403 & 73.72 & 5.949 & 19.85 & 0.490 & 72.90 & 5.735 & 23.39 \\
\cmidrule{2-14}
 & NAFNet & 0.505 & 72.14 & 5.607 & 26.71 & 0.391 & 78.28 & 5.500 & 26.33 & 0.456 & 77.24 & 5.377 & 33.08 \\
 & MoCE-IR & 0.511 & 71.66 & 5.628 & 24.42 & \best{0.389} & 77.60 & 5.623 & 25.11 & 0.461 & 75.88 & 5.508 & 29.84 \\
 & R2R & 0.513 & 73.28 & 5.689 & 24.49 & \sbest{0.391} & \sbest{80.20} & 5.577 & 25.76 & 0.464 & 78.24 & 5.555 & 29.66 \\
\cmidrule{2-14}
 & VRT & 0.532 & 71.24 & 5.143 & 23.07 & 0.411 & 68.25 & 4.882 & 21.64 & 0.499 & 71.73 & 4.797 & 25.49 \\
 & BSSTNet & 0.525 & 73.54 & 5.517 & 23.77 & 0.408 & 74.28 & 5.238 & 22.61 & 0.489 & 75.55 & 5.086 & 27.19 \\
 & SIR-Diff$^{*}$ & 0.519 & 75.08 & 6.589 & 25.51 & 0.403 & 77.72 & 5.831 & 25.41 & 0.462 & 79.95 & 6.014 & 30.52 \\
 & GARD & \sbest{0.486} & \sbest{84.22} & \sbest{3.237} & \sbest{56.87} & 0.450 & 77.12 & \best{3.381} & \sbest{58.21} & \sbest{0.436} & \sbest{85.68} & \best{3.129} & \sbest{61.38} \\
\cmidrule{2-14}
 & \paper & \best{0.369} & \best{94.53} & \best{3.177} & \best{71.20} & 0.449 & \best{81.66} & \sbest{4.142} & \best{70.98} & \best{0.329} & \best{93.33} & \sbest{3.859} & \best{72.00} \\
\midrule
\multirow{9}{*}{75\%} & Degraded input & 0.548 & 67.31 & 6.093 & 18.56 & 0.402 & 72.76 & 5.949 & 19.76 & 0.500 & 72.37 & 5.913 & 21.59 \\
\cmidrule{2-14}
 & NAFNet & 0.505 & 72.20 & 5.599 & 26.54 & \sbest{0.389} & 77.58 & 5.484 & 26.42 & 0.462 & 77.12 & 5.968 & 32.47 \\
 & MoCE-IR & 0.512 & 71.61 & 5.639 & 24.33 & \best{0.388} & 76.70 & 5.611 & 25.20 & 0.472 & 76.45 & 5.659 & 28.00 \\
 & R2R & 0.514 & 73.27 & 5.699 & 24.27 & 0.390 & \sbest{79.24} & 5.575 & 25.54 & 0.469 & 78.69 & 5.563 & 28.68 \\
\cmidrule{2-14}
 & VRT & 0.534 & 71.29 & 5.203 & 22.07 & 0.412 & 66.30 & 4.799 & 21.61 & 0.512 & 71.42 & 4.874 & 24.15 \\
 & BSSTNet & 0.528 & 73.50 & 5.585 & 23.08 & 0.406 & 73.74 & 5.224 & 22.76 & 0.506 & 74.34 & 4.967 & 26.12 \\
 & SIR-Diff$^{*}$ & 0.525 & 74.75 & 6.656 & 24.74 & 0.402 & 76.85 & 5.860 & 25.45 & 0.473 & 80.38 & 5.995 & 28.38 \\
 & GARD & \sbest{0.492} & \sbest{83.75} & \best{3.184} & \sbest{56.71} & 0.452 & 75.79 & \best{3.412} & \sbest{57.71} & \sbest{0.452} & \sbest{85.36} & \best{3.112} & \sbest{60.92} \\
\cmidrule{2-14}
 & \paper & \best{0.397} & \best{92.91} & \sbest{3.279} & \best{70.86} & 0.449 & \best{80.11} & \sbest{4.251} & \best{70.37} & \best{0.362} & \best{92.71} & \sbest{3.966} & \best{71.27} \\
\bottomrule
\end{tabular}%
}
\end{table*}

\section{Experiments}
\label{sec:experiments}

\subsection{Experimental Setup}

\noindent \textbf{Implementation and training.}
We adapt Wan 2.1 1.3B with VACE conditioning~\cite{wan2025wan,jiang2025vace}, using rank-16 LoRA~\cite{hu2022lora} in the self-attention and feed-forward layers of both the backbone and VACE blocks. Training uses Hypersim~\cite{roberts2021hypersim} and TartanGround~\cite{patel2025tartanground}, with four references and one synthetically blurred target per sample. Each reference is independently degraded with probability 0.25. We jointly train LoRA, the retrieval adapter, and the timestep gate for 1,000 steps with learning rate $10^{-4}$ and effective batch size 32, keeping the other pretrained parameters frozen. Restoration inputs have a 480-pixel short side, with dimensions aligned to the model grid. \paper uses reference conditioning and learned LoRA at inference, without VGGT. Further implementation details are provided in the supplementary material.

\noindent \textbf{Datasets and baselines.}
We evaluate motion blur on 50 DL3DV scenes~\cite{ling2024dl3dv}, 49 ScanNet++ scenes~\cite{yeshwanth2023scannetpp}, and seven ETH3D scenes~\cite{schops2017multi}. The three conditions degrade 25\%, 50\%, or 75\% of the views; these percentages describe the prevalence of degraded views, not blur strength. All methods are scored on the same fixed degraded targets, excluding unaffected views, separately for each dataset and fraction. We compare NAFNet~\cite{chen2022simple}, MoCE-IR~\cite{zamfir2025complexity}, and R2R~\cite{wang2026r2r} as single-image methods, and VRT~\cite{liang2024vrt}, BSSTNet~\cite{zhang2024blur}, SIR-Diff~\cite{mao2025sir}, and GARD~\cite{kim2026gard} as methods using multiple images. SIR-Diff$^{*}$ denotes our reproduction. Input policies differ: SIR-Diff processes consecutive groups of four views, GARD processes half-scenes of 8 or 12 views, and \paper selects four references from the full scene and reuses restored views. Target counts and additional baseline settings are provided in the supplementary material.

\begin{figure*}[!p]
    \centering
    \includegraphics[width=\textwidth]{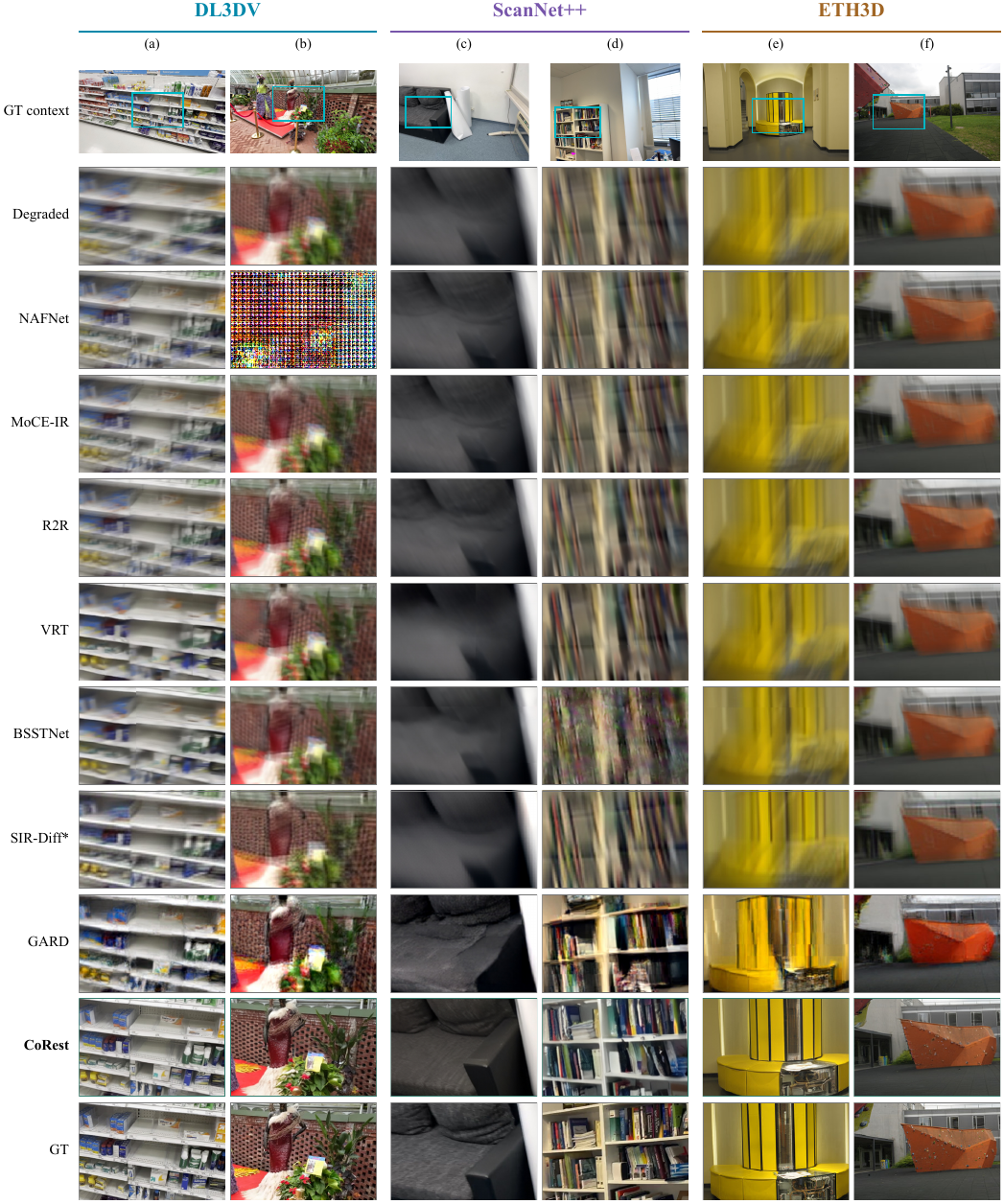}
    \caption{\textbf{Qualitative comparison with 50\% motion-blurred views.} Each dataset has two target columns. Ground-truth (GT) views mark shared crops; predictions are resized bicubically to native GT resolution. $^{*}$ denotes our SIR-Diff reproduction.}
    \label{fig:result}
\end{figure*}

\noindent \textbf{Restoration metrics.}
We report LPIPS~\cite{zhang2018unreasonable}, DreamSim~\cite{fu2023dreamsim}, NIQE~\cite{mittal2013niqe}, and MUSIQ~\cite{ke2021musiq}. LPIPS compares predictions resized to the unchanged native ground-truth resolution. DreamSim uses its model preprocessing and is expressed as $100(1-\mathrm{distance})$. NIQE and MUSIQ use native outputs and their default preprocessing. Ablations report PSNR, SSIM~\cite{wang2004ssim}, and LPIPS. Restoration scores are target means within each condition. Detailed metric configurations and preprocessing are provided in the supplementary material.

\subsection{Image Restoration}

In \Cref{tab:result-restore}, \paper achieves the highest DreamSim and MUSIQ among all compared methods at every degraded-view fraction, and the lowest LPIPS on DL3DV and ETH3D at all three fractions. At 50\% degraded views, \paper reduces LPIPS from 0.486 to 0.369 on DL3DV and from 0.436 to 0.329 on ETH3D compared with GARD, the strongest LPIPS baseline on these two datasets. At the same fraction, MUSIQ improves over GARD from 56.87 to 71.20 on DL3DV, 58.21 to 70.98 on ScanNet++, and 61.38 to 72.00 on ETH3D. Brightness and mixed-degradation results, obtained with checkpoints trained for their respective degradation settings, are provided in the supplementary material.

\noindent \textbf{Visual comparison.}
\Cref{fig:result} compares two scenes from each dataset at 50\% degraded views using identical crops across methods. \paper recovers distinct shelf boundaries, book spines, and architectural edges, while the sofa example (c) shows clearly defined cushion and armrest contours. Additional visual comparisons and crop-selection details are provided in the supplementary material.

\subsection{Downstream Tasks}

\begin{table}[tp]
\centering\small
\setlength{\tabcolsep}{3pt}
\caption{\textbf{Downstream depth consistency at 50\% degraded views.} For motion blur, DA3 predictions are aligned by one positive scale per scene and compared with clean-input predictions, not measured depth. Results on DL3DV and ETH3D use equal scene weighting. nRMSE is divided by the scene median reference depth. Colors indicate \protect\colorbox{tablered}{first} and \protect\colorbox{tableorange}{second} place per dataset. $^{*}$ denotes our SIR-Diff reproduction. Complete results are provided in the supplementary material.}
\label{tab:downstream-depth}
\resizebox{\columnwidth}{!}{%
\begin{tabular}{lcccccc}
\toprule
\multirow{2}{*}{Method} & \multicolumn{3}{c}{DL3DV} & \multicolumn{3}{c}{ETH3D} \\
\cmidrule(lr){2-4}\cmidrule(lr){5-7}
 & AbsRel$\downarrow$ & nRMSE$\downarrow$ & $\delta_1\uparrow$ & AbsRel$\downarrow$ & nRMSE$\downarrow$ & $\delta_1\uparrow$ \\
\midrule
Degraded input & 0.122 & 0.505 & 0.827 & 0.114 & 0.347 & 0.842 \\
\midrule
NAFNet & 0.122 & 0.493 & 0.827 & 0.118 & 0.340 & 0.838 \\
MoCE-IR & 0.118 & 0.488 & 0.832 & 0.110 & 0.338 & 0.845 \\
R2R & 0.112 & 0.474 & 0.840 & 0.101 & 0.317 & 0.862 \\
\midrule
VRT & 0.124 & 0.523 & 0.820 & 0.145 & 0.397 & 0.783 \\
BSSTNet & 0.118 & 0.497 & 0.833 & 0.119 & 0.345 & 0.840 \\
SIR-Diff$^{*}$ & 0.113 & 0.467 & 0.846 & 0.106 & 0.313 & 0.849 \\
GARD & \sbest{0.086} & \sbest{0.284} & \sbest{0.913} & \sbest{0.087} & \sbest{0.256} & \sbest{0.907} \\
\midrule
\paper & \best{0.071} & \best{0.236} & \best{0.936} & \best{0.075} & \best{0.211} & \best{0.917} \\
\bottomrule
\end{tabular}%
}
\end{table}

\noindent \textbf{Depth consistency.}
We run Depth Anything 3 (DA3-GIANT-1.1)~\cite{lin2026depthanything3} on complete sampled scenes from DL3DV and ETH3D, replacing blurred targets with restored images and preserving the clean context. We measure consistency with predictions from the original clean scene, rather than accuracy against measured depth ground truth. After fitting one positive scale per scene, condition, and method, we measure absolute relative error (AbsRel), normalized RMSE (nRMSE), and $\delta_1$ on the restored targets, averaging scenes equally.

\paper improves all three depth metrics over degraded inputs and every restoration baseline on both datasets at all three fractions. At 50\% degraded views (\Cref{tab:downstream-depth}), \paper obtains AbsRel of 0.071 on DL3DV and 0.075 on ETH3D, compared with 0.113 and 0.106 for SIR-Diff. Complete results at all three fractions and evaluation details are provided in the supplementary material.

\begin{table}[tp]
\centering\small
\setlength{\tabcolsep}{3pt}
\caption{\textbf{Downstream feature matching at 50\% degraded views.} Mean OmniGlue counts on fixed motion-blur target pairs from DL3DV and ETH3D. Matches counts correspondences at the native threshold of 0.001; Conf. counts matches with confidence $\geq 0.01$. Both are higher-is-better counts, not verified inliers. Colors indicate \protect\colorbox{tablered}{first} and \protect\colorbox{tableorange}{second} place per dataset, excluding clean input. $^{*}$ denotes our SIR-Diff reproduction. Complete results are provided in the supplementary material.}
\label{tab:downstream-matching}
\resizebox{\columnwidth}{!}{%
\begin{tabular}{lcccc}
\toprule
\multirow{2}{*}{Method} & \multicolumn{2}{c}{DL3DV} & \multicolumn{2}{c}{ETH3D} \\
\cmidrule(lr){2-3}\cmidrule(lr){4-5}
 & Matches$\uparrow$ & Conf.$\uparrow$ & Matches$\uparrow$ & Conf.$\uparrow$ \\
\midrule
Clean input (reference) & 282.1 & 227.8 & 151.0 & 116.0 \\
Degraded input & 59.38 & 37.66 & 24.86 & 9.286 \\
\midrule
NAFNet & 118.6 & 82.96 & 43.57 & 22.29 \\
MoCE-IR & 98.82 & 69.94 & 29.00 & 11.43 \\
R2R & 101.1 & 71.36 & 38.57 & 23.00 \\
\midrule
VRT & 101.4 & 69.86 & 41.29 & 19.14 \\
BSSTNet & 111.7 & 76.44 & 38.86 & 19.14 \\
SIR-Diff$^{*}$ & 87.48 & 62.96 & 41.71 & 24.71 \\
GARD & \sbest{184.9} & \sbest{132.7} & \sbest{94.86} & \sbest{60.29} \\
\midrule
\paper & \best{262.2} & \best{206.8} & \best{131.7} & \best{92.43} \\
\bottomrule
\end{tabular}%
}
\end{table}

\noindent \textbf{Feature matching.}
We evaluate OmniGlue~\cite{jiang2024omniglue} on one fixed pair of degraded targets per scene and fraction, shared across all methods. Outputs are resized to the native ground-truth grid and then downscaled to a maximum long side of 640 pixels. We report mean correspondence counts at the native threshold and at confidence $\geq 0.01$, retaining zero-match pairs. Clean images provide a reference and are excluded from the rankings.

\Cref{tab:downstream-matching} reports the 50\% condition, where \paper leads all baselines in both counts on both datasets. At 50\%, \paper yields 262.2 and 131.7 native matches on DL3DV and ETH3D, versus 87.48 and 41.71 for SIR-Diff. Across all fractions, \paper leads all baselines on DL3DV and in confidence-filtered counts on ETH3D; GARD has more native matches on ETH3D at 25\%. These counts measure matching support, not ground-truth-verified correspondence accuracy. Complete results at all three fractions and pair-sampling details are provided in the supplementary material.

\subsection{Ablation Study}
\label{sec:ablation}

We conduct motion-blur ablations on DL3DV at 50\% degraded views, reporting PSNR, SSIM, and LPIPS.

\suppressfloats[t]
\begin{table}[tp]
\centering\small
\setlength{\tabcolsep}{3pt}
\caption{\textbf{Training and inference ablations on DL3DV at 50\% degraded views.} For motion blur, unguided LoRA adapts self-attention alone (Attention-only) or also feed-forward layers (Attention+FFN). \paper adds geometric training to Attention+FFN, without inference-time VGGT; \paper{} + VGGT activates retrieval in the same checkpoint. Colors indicate \protect\colorbox{tablered}{first} and \protect\colorbox{tableorange}{second}. Complete results are provided in the supplementary material.}
\label{tab:ablate-architecture}
\resizebox{0.7\columnwidth}{!}{%
\begin{tabular}{lccc}
\toprule
Configuration & PSNR$\uparrow$ & SSIM$\uparrow$ & LPIPS$\downarrow$ \\
\midrule
Attention-only & 18.37 & 0.514 & 0.391 \\
Attention+FFN & 18.87 & 0.527 & 0.373 \\
\paper{} + VGGT & \sbest{19.02} & \sbest{0.531} & \best{0.368} \\
\midrule
\paper & \best{19.04} & \best{0.533} & \sbest{0.369} \\
\bottomrule
\end{tabular}%
}
\end{table}

\noindent \textbf{LoRA modules and geometric training.}
\Cref{tab:ablate-architecture} compares Attention-only, Attention+FFN, and \paper as three separately trained configurations, all evaluated without VGGT at inference. Attention-only and Attention+FFN are trained without the retrieval branch or its auxiliary loss; \paper uses Attention+FFN LoRA with geometric guidance during training. Extending LoRA to the feed-forward layers reduces LPIPS from 0.391 to 0.373; geometric training further reduces it to 0.369 while improving PSNR and SSIM. These gains persist after the retrieval branch is removed. Results at all three degraded-view fractions are provided in the supplementary material.

\noindent \textbf{Adding VGGT at inference.}
\Cref{tab:ablate-architecture} also compares \paper with \paper{} + VGGT using the same checkpoint and reference-selection policy. At 50\% degraded views, activating retrieval changes PSNR by less than 0.022 dB, SSIM by less than 0.0013, and LPIPS by less than 0.0006. Together with the gains over unguided adaptation, these small changes suggest that the model learns to use cross-view information during training without relying on explicit geometric retrieval at inference. Full results on DL3DV, ScanNet++, and ETH3D at all three fractions are provided in the supplementary material.

\begin{table}[t]
\centering\small
\setlength{\tabcolsep}{3pt}
\caption{\textbf{Number of reference images.} \paper on DL3DV motion blur at 50\% degraded views, varying the inference reference count with one checkpoint trained using four references. Colors indicate \protect\colorbox{tablered}{first} and \protect\colorbox{tableorange}{second} place.}
\label{tab:ablate-references}
\resizebox{0.6\columnwidth}{!}{%
\begin{tabular}{cccc}
\toprule
References & PSNR$\uparrow$ & SSIM$\uparrow$ & LPIPS$\downarrow$ \\
\midrule
1 & 18.58 & 0.525 & 0.413 \\
2 & 18.98 & \best{0.534} & 0.381 \\
3 & \sbest{19.02} & 0.533 & 0.373 \\
5 & 19.01 & 0.531 & \best{0.368} \\
6 & 18.98 & 0.529 & 0.369 \\
\midrule
4 (ours) & \best{19.04} & \sbest{0.533} & \sbest{0.369} \\
\bottomrule
\end{tabular}%
}
\end{table}

\noindent \textbf{Reference count.}
\Cref{tab:ablate-references} varies the number of references at inference using the same checkpoint trained with four references. Moving from one to four references reduces LPIPS from 0.413 to 0.369 and improves PSNR from 18.58 to 19.04 dB. Although the best scores occur at different reference counts, four references capture most of the improvement while keeping the input sequence short.

\begin{table}[tp]
\centering\small
\setlength{\tabcolsep}{3pt}
\caption{\textbf{Reference selection, order, and reuse.} \paper on DL3DV motion blur at 50\% degraded views. All rows use the same checkpoint without VGGT. Reuse marks whether restored outputs are eligible as references ($\checkmark$: yes; $\times$: no; --: not applicable to wrong-scene references). Colors indicate \protect\colorbox{tablered}{first} and \protect\colorbox{tableorange}{second} place. Complete results are provided in the supplementary material.}
\label{tab:ablate-selection}
\resizebox{\columnwidth}{!}{%
\begin{tabular}{lcccc}
\toprule
Reference input & Reuse & PSNR$\uparrow$ & SSIM$\uparrow$ & LPIPS$\downarrow$ \\
\midrule
Wrong scene & -- & 17.08 & 0.467 & 0.565 \\
Random selection & $\checkmark$ & 18.39 & 0.507 & 0.429 \\
Shuffled order & $\checkmark$ & \sbest{19.01} & \sbest{0.531} & 0.370 \\
Matching-based selection & $\times$ & 18.93 & 0.528 & \best{0.367} \\
\midrule
Matching-based selection (ours) & $\checkmark$ & \best{19.04} & \best{0.533} & \sbest{0.369} \\
\bottomrule
\end{tabular}%
}
\end{table}

\noindent \textbf{Reference content, order, and reuse.}
In \Cref{tab:ablate-selection}, LPIPS rises from 0.369 with matching-based selection to 0.429 with random selection and 0.565 with references from another scene. Shuffling the selected references changes LPIPS only to 0.370, indicating that reference relevance matters more than their order. All variants use the same trained checkpoint without inference-time VGGT. The no-reuse variant selects references from original inputs, retaining the original degraded versions of already processed views instead of their restored outputs. With matching-based selection, reusing restored outputs raises PSNR from 18.93 to 19.04 dB and SSIM from 0.528 to 0.533, but slightly increases LPIPS from 0.367 to 0.369.

Each policy changes the reference images supplied to VACE throughout sequential restoration, so its effect includes changes to the reference pool for later targets. Complete results at all three fractions and details of the no-reuse policy are provided in the supplementary material.

\section{Conclusion}

We presented \paper, a reference-conditioned restoration method that recovers degraded images using complementary observations of the same scene. To make this evidence useful across viewpoint changes, we adapt a pretrained video generative model with geometric guidance: during training, VGGT associates target and reference regions, guiding the retrieval of reference appearance features for restoration. The learned LoRA and reference conditioning retain the benefit of this training, enabling inference without VGGT. Restored views can then support subsequent targets through sequential reuse. Experiments demonstrate leading perceptual quality across three datasets and improved depth consistency and feature-matching support. Brightness and mixed-degradation experiments further show that the framework can adapt to different degradation types. Together, these results demonstrate the value of learning from geometric guidance to restore scene-specific details and produce images useful for downstream vision tasks.

\FloatBarrier
\section*{LLM Usage Statement}
We used ChatGPT (GPT-6) to assist with experimental code and workflows, organizing and analyzing results, and drafting and revising the manuscript. ChatGPT image-generation tools were also used to assist with figure preparation. The authors reviewed and verified all code, experimental results, citations, and manuscript content, and take full responsibility for the final work.

{
    \small
    \bibliographystyle{ieeenat_fullname}
    \bibliography{main}
}

\clearpage
\hypersetup{pageanchor=false}
\setcounter{page}{1}
\maketitlesupplementary
\appendix

\section{Implementation Details}
\label{sec:supp-implementation}

\noindent \textbf{Training samples.}
We concatenate the Hypersim and TartanGround training datasets. On TartanGround, we sample a target and draw four distinct references from a surrounding window of up to 300 frames, with Gaussian probabilities favoring nearby frames. Half of these reference sets are ordered from farther to nearer frame indices relative to the target; the remaining sets retain their sampled order. On Hypersim, the target and four references are sampled uniformly without replacement from the scene. Each view is encoded independently by the VAE. The target is always degraded, and each reference is degraded independently with probability 0.25; all supervision uses the corresponding original clean target.

\noindent \textbf{Degradation and resizing.}
The training motion-blur transform samples random trajectory kernels. Kernel width is obtained by rounding a uniform sample between 10 and 100 pixels, and the trajectory intensity is sampled uniformly between 0.1 and 1. Images are resized with BOX interpolation to a 480-pixel short side, with the other dimension rounded down to a multiple of 16. This approximately preserves aspect ratio without a square crop. The 25\%, 50\%, and 75\% test conditions specify degraded-view proportions, with fixed targets shared by all methods; they do not specify degradation strength. Original clean target images are used only for training supervision or evaluation, never as inference references for those targets.

\noindent \textbf{Optimization.}
We use eight GPUs with one sample per GPU and four gradient accumulation steps, giving an effective batch size of 32. LoRA, the retrieval adapter, and the timestep gate use a learning rate of $10^{-4}$ with cosine decay and 50 warmup steps. Training lasts 1,000 optimizer steps. Rank-16 LoRA adapts self-attention query, key, value, and output projections and the feed-forward projections in both the video backbone and VACE blocks. All other pretrained parameters, including the conditioning patch embedding, remain frozen. The flow-matching loss scores only the target view; the reference-view loss weight is zero. The confidence-weighted retrieval loss uses Smooth L1 with transition parameter 0.1 and overall weight 0.1. We use seed 42.

\noindent \textbf{Geometric retrieval.}
VGGT inputs have a 336-pixel short side, adjusted for patch-grid alignment. Descriptors are extracted from aggregator index 17 using the difference between global and frame features. They are bilinearly resized to the native VACE conditioning grid and then $\ell_2$-normalized. Each target token retrieves four tokens across the reference views with softmax temperature 0.07. The retrieved values are raw VACE conditioning features, not VGGT descriptors. The adapter has hidden width 256. Match confidence is computed with a sigmoid using similarity threshold 0.2 and temperature 0.05. The timestep gate is initialized to 0.1, and training uses retrieval-branch dropout of 0.1. The residual is added at target positions in every VACE control hint.

\noindent \textbf{Inference and reference selection.}
OmniGlue~\cite{jiang2024omniglue} selects the reference views used at inference. The scene manifest identifies the degraded views to restore; reference selection uses the observed images, without clean target images or ground-truth cameras. For matching, we resize images to a 320-pixel short side with Lanczos interpolation, preserving aspect ratio. The score for an image pair is the number of OmniGlue correspondences with confidence $\geq0.01$. We initially score all pairs involving at least one degraded view. If both views remain degraded, we subtract 100 from the count, favoring cleaner references without excluding degraded candidates.

At each iteration, we sum the positive pairwise scores for each remaining degraded target and choose the target with the largest sum. We select its four highest-scoring reference views from the scene, order them by increasing score, and place the degraded target last in the conditioning sequence. Scores below zero do not contribute to target priority, but remain in the ranking used to select references. Thus, target priority depends on its matching support across the scene, while reference selection retains the four strongest individual pairs.

We restore the selected target using 30 UniPC sampling steps, flow shift 3, guidance scale 1, and seed 42. The generated target replaces its degraded version in both the restoration and matching image pools. We mark it as processed and recompute its OmniGlue scores against the other views; pairs involving this restored view no longer receive the degraded--degraded penalty. Original clean and already restored views remain eligible as references but are not selected as restoration targets. We repeat this procedure until every listed degraded view has been restored once. Every output is reused, without an output-quality acceptance threshold.

OmniGlue remains active for view selection when the geometric retrieval branch (VGGT, retrieval adapter, and timestep gate) is omitted at \paper inference. The jointly trained LoRA and VACE reference conditioning use the selected views to restore the target. This inference configuration differs from a model trained without geometric retrieval.

\section{Restoration Evaluation}
\label{sec:supp-restoration}

\noindent \textbf{Targets and aggregation.}
We evaluate only the degraded targets listed in each fixed scene manifest. The three fractions contain 312/599/916 targets on DL3DV, 195/386/597 on ScanNet++, and 19/49/78 on ETH3D, respectively. ETH3D excludes the easy split. A physical view can occur in more than one fraction, so these are condition--target cases rather than independent images. We average targets within each dataset and fraction and report the fractions separately.

\noindent \textbf{Full-reference metrics.}
Ground-truth RGB images retain their original resolution and pixel values: $960\times540$ for DL3DV, $1920\times1440$ for ScanNet++, and $768\times512$ for ETH3D. Predictions are resized directly to this grid with PIL bicubic interpolation for PSNR, SSIM, and LPIPS, with no intermediate resize, cropping, mask, or color alignment. PSNR is computed per image before averaging. SSIM uses Gaussian weighting and an $11\times11$ window. LPIPS uses VGG version 0.1 in FP32. DreamSim uses the DINOv2 ViT-B/14 patch model; original predictions and ground-truth images enter its own preprocessing independently. Its score is $100(1-\mathrm{distance})$.

\noindent \textbf{No-reference metrics and baseline handling.}
NIQE uses \texttt{niqe\_matlab}, and MUSIQ uses the KonIQ-10k weights in pyiqa 0.1.16, with each implementation's default preprocessing on native outputs. BSSTNet falls back to the degraded input in 85 condition--target cases: 24 on DL3DV, 56 on ScanNet++, and five on ETH3D. These cases remain in all averages. For R2R, we use the five-degradation finetuned checkpoint with automatic prompt retrieval, supplying one image and no degradation label. Our SIR-Diff reproduction uses checkpoint 30100, 50 denoising steps, processing resolution 576, FP16 autocasting, and seed 42. Views are grouped consecutively into non-overlapping groups of four. GARD restores each half-scene independently, using 12 views per group on DL3DV and eight on the other datasets. \paper can select four references from the full scene and reuse earlier outputs. Shared evaluation targets and metrics do not equalize these context policies.

\section{Downstream Evaluation}
\label{sec:supp-downstream}

\begin{table}[tp]
\centering\small
\setlength{\tabcolsep}{3pt}
\caption{\textbf{Downstream depth consistency on DL3DV and ETH3D.} For motion blur, DA3 predictions are aligned by one positive scale per scene and compared with clean-input predictions, not measured depth. Each degraded-view fraction is evaluated separately, with equal scene weighting. nRMSE is divided by the scene median reference depth. Colors indicate \protect\colorbox{tablered}{first} and \protect\colorbox{tableorange}{second} place per dataset and fraction. $^{*}$ denotes our SIR-Diff reproduction.}
\label{tab:downstream-depth-full}
\resizebox{\columnwidth}{!}{%
\begin{tabular}{clcccccc}
\toprule
\multirow{2}{*}{Fraction} & \multirow{2}{*}{Method} & \multicolumn{3}{c}{DL3DV} & \multicolumn{3}{c}{ETH3D} \\
\cmidrule(lr){3-5}\cmidrule(lr){6-8}
 & & AbsRel$\downarrow$ & nRMSE$\downarrow$ & $\delta_1\uparrow$ & AbsRel$\downarrow$ & nRMSE$\downarrow$ & $\delta_1\uparrow$ \\
\midrule
\multirow{9}{*}{25\%} & Degraded input & 0.123 & 0.519 & 0.821 & 0.093 & 0.258 & 0.889 \\
\cmidrule{2-8}
 & NAFNet & 0.115 & 0.484 & 0.834 & 0.107 & 0.280 & 0.850 \\
 & MoCE-IR & 0.115 & 0.485 & 0.834 & 0.107 & 0.278 & 0.844 \\
 & R2R & 0.112 & 0.471 & 0.839 & 0.094 & 0.268 & 0.876 \\
\cmidrule{2-8}
 & VRT & 0.126 & 0.540 & 0.816 & 0.134 & 0.347 & 0.789 \\
 & BSSTNet & 0.118 & 0.521 & 0.829 & 0.097 & 0.266 & 0.877 \\
 & SIR-Diff$^{*}$ & 0.109 & 0.467 & 0.847 & 0.086 & 0.274 & 0.892 \\
 & GARD & \sbest{0.086} & \sbest{0.284} & \sbest{0.914} & \sbest{0.069} & \sbest{0.189} & \sbest{0.936} \\
\cmidrule{2-8}
 & \paper & \best{0.062} & \best{0.219} & \best{0.940} & \best{0.053} & \best{0.160} & \best{0.959} \\
\midrule
\multirow{9}{*}{50\%} & Degraded input & 0.122 & 0.505 & 0.827 & 0.114 & 0.347 & 0.842 \\
\cmidrule{2-8}
 & NAFNet & 0.122 & 0.493 & 0.827 & 0.118 & 0.340 & 0.838 \\
 & MoCE-IR & 0.118 & 0.488 & 0.832 & 0.110 & 0.338 & 0.845 \\
 & R2R & 0.112 & 0.474 & 0.840 & 0.101 & 0.317 & 0.862 \\
\cmidrule{2-8}
 & VRT & 0.124 & 0.523 & 0.820 & 0.145 & 0.397 & 0.783 \\
 & BSSTNet & 0.118 & 0.497 & 0.833 & 0.119 & 0.345 & 0.840 \\
 & SIR-Diff$^{*}$ & 0.113 & 0.467 & 0.846 & 0.106 & 0.313 & 0.849 \\
 & GARD & \sbest{0.086} & \sbest{0.284} & \sbest{0.913} & \sbest{0.087} & \sbest{0.256} & \sbest{0.907} \\
\cmidrule{2-8}
 & \paper & \best{0.071} & \best{0.236} & \best{0.936} & \best{0.075} & \best{0.211} & \best{0.917} \\
\midrule
\multirow{9}{*}{75\%} & Degraded input & 0.121 & 0.499 & 0.829 & 0.109 & 0.358 & 0.853 \\
\cmidrule{2-8}
 & NAFNet & 0.119 & 0.484 & 0.832 & 0.112 & 0.341 & 0.848 \\
 & MoCE-IR & 0.116 & 0.477 & 0.838 & 0.102 & 0.335 & 0.866 \\
 & R2R & 0.111 & 0.461 & 0.844 & 0.100 & 0.320 & 0.863 \\
\cmidrule{2-8}
 & VRT & 0.125 & 0.517 & 0.824 & 0.151 & 0.453 & 0.761 \\
 & BSSTNet & 0.114 & 0.480 & 0.839 & 0.120 & 0.359 & 0.824 \\
 & SIR-Diff$^{*}$ & 0.113 & 0.472 & 0.842 & 0.096 & 0.322 & 0.869 \\
 & GARD & \sbest{0.089} & \sbest{0.303} & \sbest{0.907} & \sbest{0.093} & \sbest{0.271} & \sbest{0.892} \\
\cmidrule{2-8}
 & \paper & \best{0.077} & \best{0.259} & \best{0.925} & \best{0.073} & \best{0.214} & \best{0.926} \\
\bottomrule
\end{tabular}%
}
\end{table}

\begin{table}[tp]
\centering\small
\setlength{\tabcolsep}{3pt}
\caption{\textbf{Downstream feature matching with OmniGlue.} Mean match counts on fixed pairs of motion-blur targets, reported separately for each degraded-view fraction. \emph{Matches} reports the number of correspondences at the native threshold of 0.001; \emph{Conf.} reports the number with confidence $\geq 0.01$. Colors indicate \protect\colorbox{tablered}{first} and \protect\colorbox{tableorange}{second} place per dataset and fraction, excluding the clean-input reference. $^{*}$ denotes our SIR-Diff reproduction.}
\label{tab:downstream-matching-full}
\resizebox{\columnwidth}{!}{%
\begin{tabular}{clcccc}
\toprule
\multirow{2}{*}{Fraction} & \multirow{2}{*}{Method} & \multicolumn{2}{c}{DL3DV} & \multicolumn{2}{c}{ETH3D} \\
\cmidrule(lr){3-4}\cmidrule(lr){5-6}
 & & Matches$\uparrow$ & Conf.$\uparrow$ & Matches$\uparrow$ & Conf.$\uparrow$ \\
\midrule
\multirow{10}{*}{25\%} & Clean input (reference) & 287.7 & 237.5 & 117.0 & 84.60 \\
 & Degraded input & 57.10 & 36.10 & 28.60 & 17.20 \\
\cmidrule{2-6}
 & NAFNet & 102.1 & 71.33 & 36.40 & 20.00 \\
 & MoCE-IR & 91.53 & 63.24 & 33.00 & 21.80 \\
 & R2R & 92.86 & 62.55 & 38.40 & 19.20 \\
\cmidrule{2-6}
 & VRT & 82.73 & 51.80 & 30.60 & 15.20 \\
 & BSSTNet & 99.08 & 63.78 & 35.80 & 21.60 \\
 & SIR-Diff$^{*}$ & 87.37 & 64.92 & 30.00 & 21.20 \\
 & GARD & \sbest{184.6} & \sbest{136.9} & \best{101.2} & \sbest{58.40} \\
\cmidrule{2-6}
 & \paper & \best{280.2} & \best{229.5} & \sbest{99.60} & \best{65.20} \\
\midrule
\multirow{10}{*}{50\%} & Clean input (reference) & 282.1 & 227.8 & 151.0 & 116.0 \\
 & Degraded input & 59.38 & 37.66 & 24.86 & 9.286 \\
\cmidrule{2-6}
 & NAFNet & 118.6 & 82.96 & 43.57 & 22.29 \\
 & MoCE-IR & 98.82 & 69.94 & 29.00 & 11.43 \\
 & R2R & 101.1 & 71.36 & 38.57 & 23.00 \\
\cmidrule{2-6}
 & VRT & 101.4 & 69.86 & 41.29 & 19.14 \\
 & BSSTNet & 111.7 & 76.44 & 38.86 & 19.14 \\
 & SIR-Diff$^{*}$ & 87.48 & 62.96 & 41.71 & 24.71 \\
 & GARD & \sbest{184.9} & \sbest{132.7} & \sbest{94.86} & \sbest{60.29} \\
\cmidrule{2-6}
 & \paper & \best{262.2} & \best{206.8} & \best{131.7} & \best{92.43} \\
\midrule
\multirow{10}{*}{75\%} & Clean input (reference) & 296.6 & 240.9 & 161.3 & 133.4 \\
 & Degraded input & 45.56 & 26.96 & 21.43 & 14.00 \\
\cmidrule{2-6}
 & NAFNet & 99.72 & 64.22 & 44.57 & 29.43 \\
 & MoCE-IR & 85.98 & 53.38 & 38.29 & 23.29 \\
 & R2R & 86.52 & 53.78 & 37.43 & 24.57 \\
\cmidrule{2-6}
 & VRT & 86.58 & 51.74 & 31.14 & 16.43 \\
 & BSSTNet & 98.56 & 60.26 & 38.14 & 21.43 \\
 & SIR-Diff$^{*}$ & 75.94 & 48.74 & 32.57 & 23.29 \\
 & GARD & \sbest{192.0} & \sbest{139.0} & \sbest{91.57} & \sbest{58.29} \\
\cmidrule{2-6}
 & \paper & \best{269.8} & \best{208.1} & \best{107.9} & \best{83.14} \\
\bottomrule
\end{tabular}%
}
\end{table}

\Cref{tab:downstream-depth-full,tab:downstream-matching-full} report complete downstream results at 25\%, 50\%, and 75\% degraded views on DL3DV and ETH3D. The main paper shows the 50\% condition. \paper improves all depth metrics over every baseline across the six conditions. It also exceeds SIR-Diff in both matching counts throughout.

\noindent \textbf{Depth consistency.}
DA3-GIANT-1.1 receives full sampled scenes with 24 DL3DV views or 16 ETH3D views. We replace only the degraded targets with each method's output, retaining the original clean context. Outputs are resized to the sampled RGB grid before DA3's standard 504-pixel upper-bound resizing. We supply no ground-truth cameras. One clean-input prediction per scene is reused as the reference for all methods and fractions.

For each scene, condition, and method, we fit a single positive scale as the median reference-to-prediction depth ratio over all scored target pixels. We fit neither a shift nor separate per-frame scales. We score finite positive reference depths without confidence filtering. AbsRel and $\delta_1$ use the aligned predictions, with $\delta_1$ counting pixels whose symmetric depth ratio is below 1.25. Normalized RMSE (nRMSE) is RMSE divided by the scene's reference median depth and is dimensionless. We average frame scores within each scene, then weight scenes equally. These measurements assess agreement with the clean-input estimator, not accuracy against independently measured geometry.

\begin{figure*}[!p]
\centering
\includegraphics[width=\textwidth]{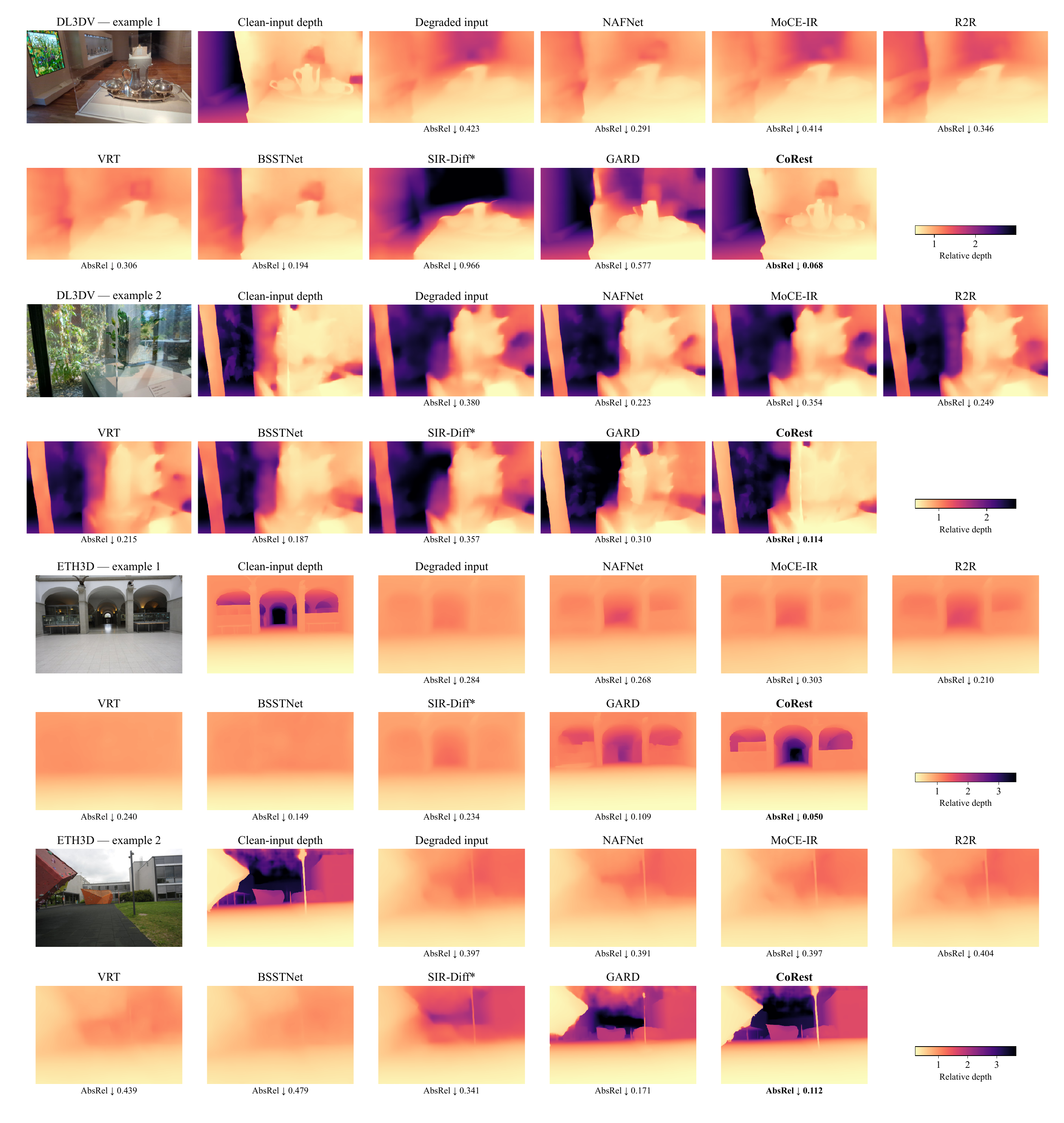}
\caption{\textbf{Depth consistency, set 1.} Two targets from each of DL3DV and ETH3D at 50\% degraded views. Each two-row block shows the clean RGB view, the clean-input DA3 depth reference, and depth predictions from degraded or restored inputs. Each prediction retains its evaluation scene-level scale alignment, and all methods use a common color range within each block; displayed depths are divided by the clean-reference scene median, and the range spans the 1st--99th percentiles of the target reference depth. AbsRel is reported per target. The reference is a model prediction, not measured ground-truth depth. \paper omits VGGT at inference; $^{*}$ denotes our SIR-Diff reproduction.}
\label{fig:supp-depth-visual-1}
\end{figure*}

\begin{figure*}[!p]
\centering
\includegraphics[width=\textwidth]{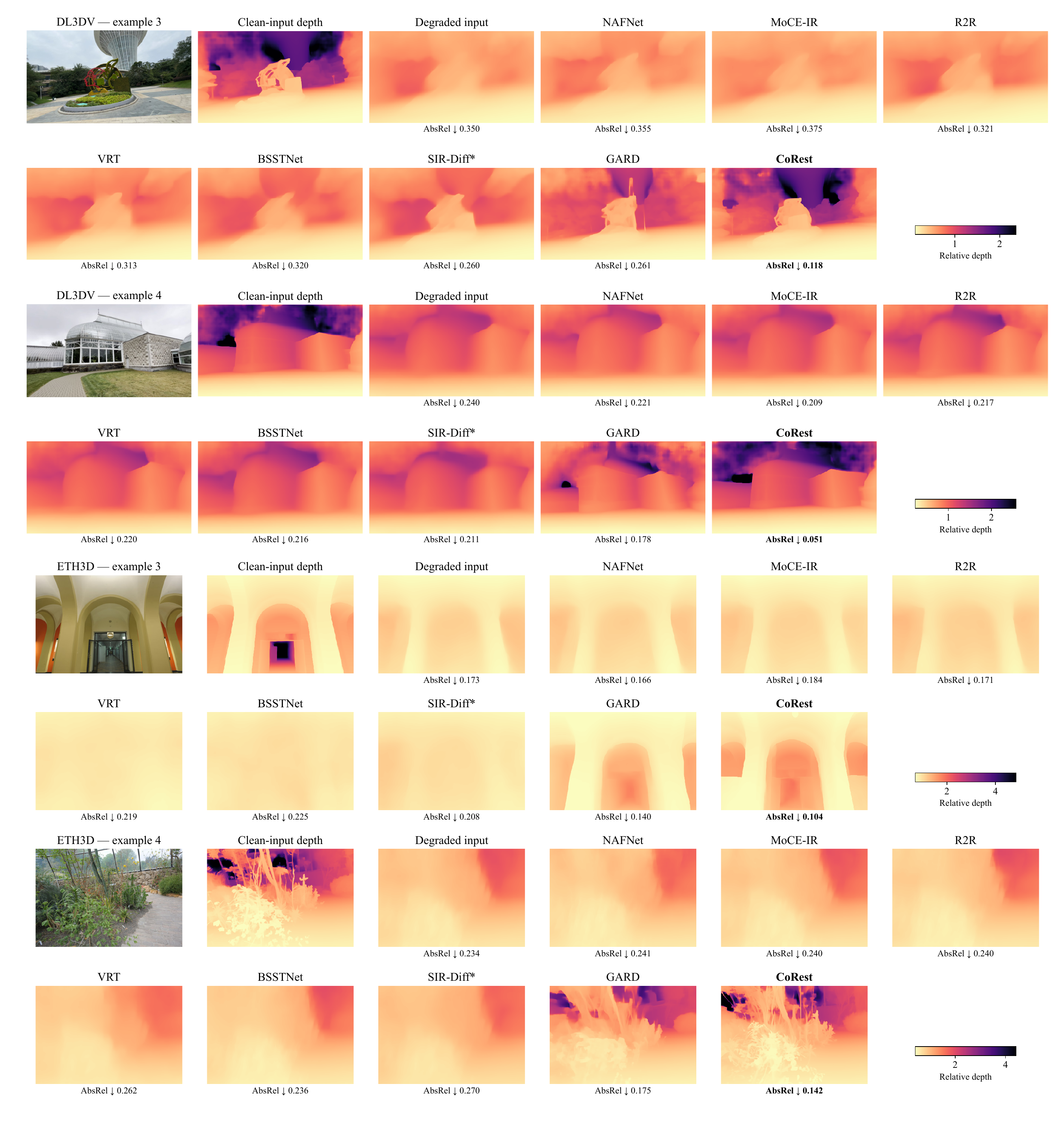}
\caption{\textbf{Depth consistency, set 2.} Two targets from each of DL3DV and ETH3D at 50\% degraded views. Each two-row block shows the clean RGB view, the clean-input DA3 depth reference, and depth predictions from degraded or restored inputs. Each prediction retains its evaluation scene-level scale alignment, and all methods use a common color range within each block; displayed depths are divided by the clean-reference scene median, and the range spans the 1st--99th percentiles of the target reference depth. AbsRel is reported per target. The reference is a model prediction, not measured ground-truth depth. \paper omits VGGT at inference; $^{*}$ denotes our SIR-Diff reproduction.}
\label{fig:supp-depth-visual-2}
\end{figure*}

\Cref{fig:supp-depth-visual-1,fig:supp-depth-visual-2} show four selected targets per dataset at 50\% degraded views, comparing all seven restoration baselines with \paper. The examples illustrate recovery of object boundaries and scene layout, including display objects, archways, and vegetation, that are less distinct in the degraded-input predictions. We retain the scene-level scale alignment used for evaluation and use a shared color range across methods for each target; the accompanying AbsRel is computed for that target. 

\noindent \textbf{Feature matching.}
For each scene and fraction, we uniformly sample one unordered pair of degraded targets using a deterministic SHA256-based seed derived from seed 42, the dataset, the scene identifier, and the condition. Every method uses the same pair. Scenes with fewer than two targets are omitted, giving 49/50/50 pairs on DL3DV and 5/7/7 pairs on ETH3D at 25\%/50\%/75\%. Each output is first resized bicubically to its original ground-truth dimensions and then downscaled, if needed, to a maximum long side of 640 pixels. There is no upsampling at this second stage and no cropping.

We use the pretrained OmniGlue matcher with at most 1,024 keypoints, its native acceptance threshold of 0.001, and an additional count at confidence $\geq0.01$. Means include zero-match pairs. One pair per scene gives equal scene weighting. The selected pair can differ across fractions, so clean-input counts also vary across fractions. No geometric ground-truth verification is applied. Because OmniGlue also drives reference selection, this experiment measures downstream matching support under a shared matcher and should be interpreted together with the independent depth-consistency evaluation.

\begin{figure*}[!p]
\centering
\includegraphics[width=\textwidth]{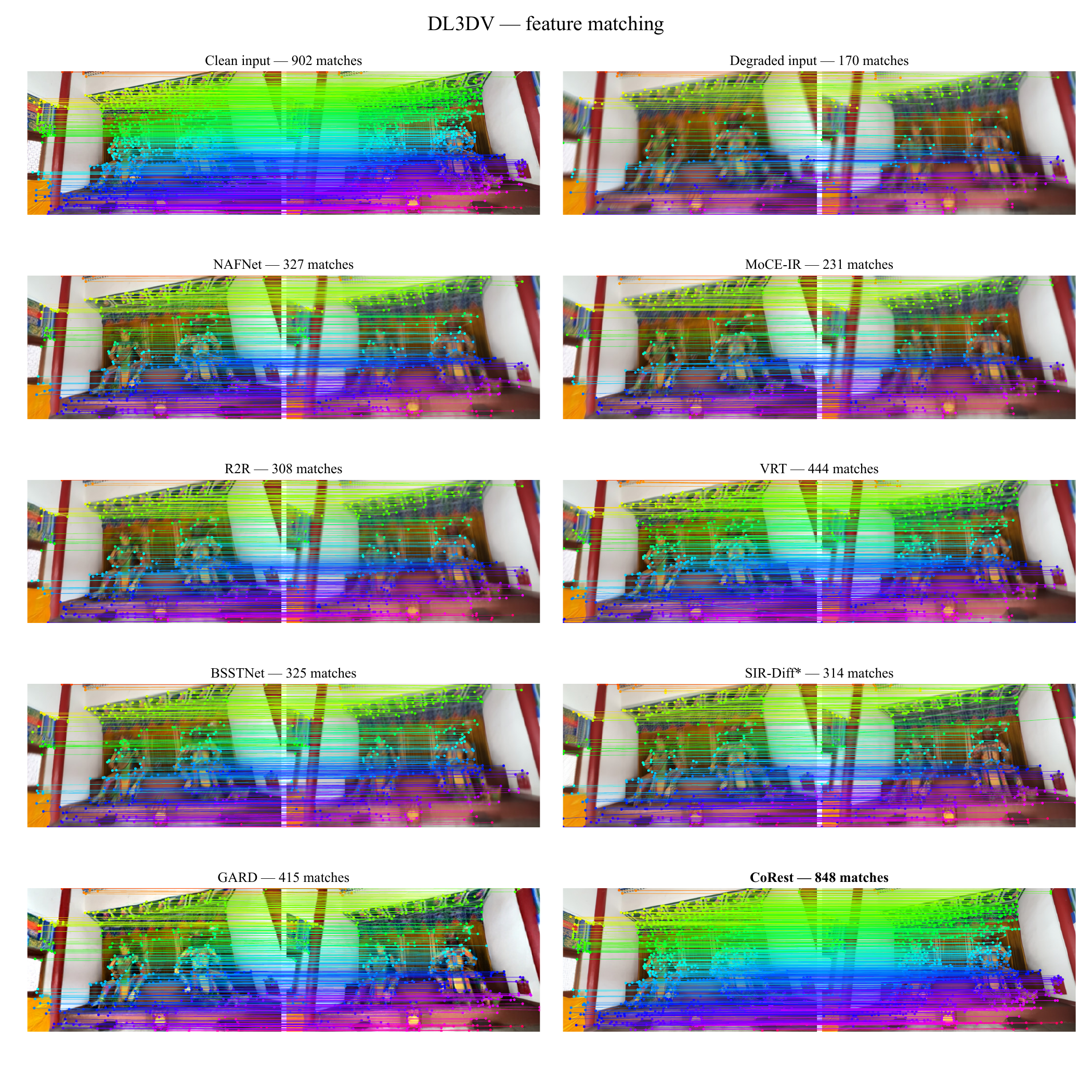}
\caption{\textbf{Feature matching on DL3DV.} One selected image pair at 50\% degraded views, held fixed across all methods. Panels are ordered from left to right and top to bottom and show all OmniGlue matches accepted at its native confidence threshold of 0.001, with counts above each panel. Colors distinguish correspondences by location, not correctness. Clean-input matches provide a reference. \paper uses no VGGT at inference; $^{*}$ denotes our SIR-Diff reproduction.}
\label{fig:supp-matching-visual-dl3dv}
\end{figure*}

\begin{figure*}[!p]
\centering
\includegraphics[width=\textwidth]{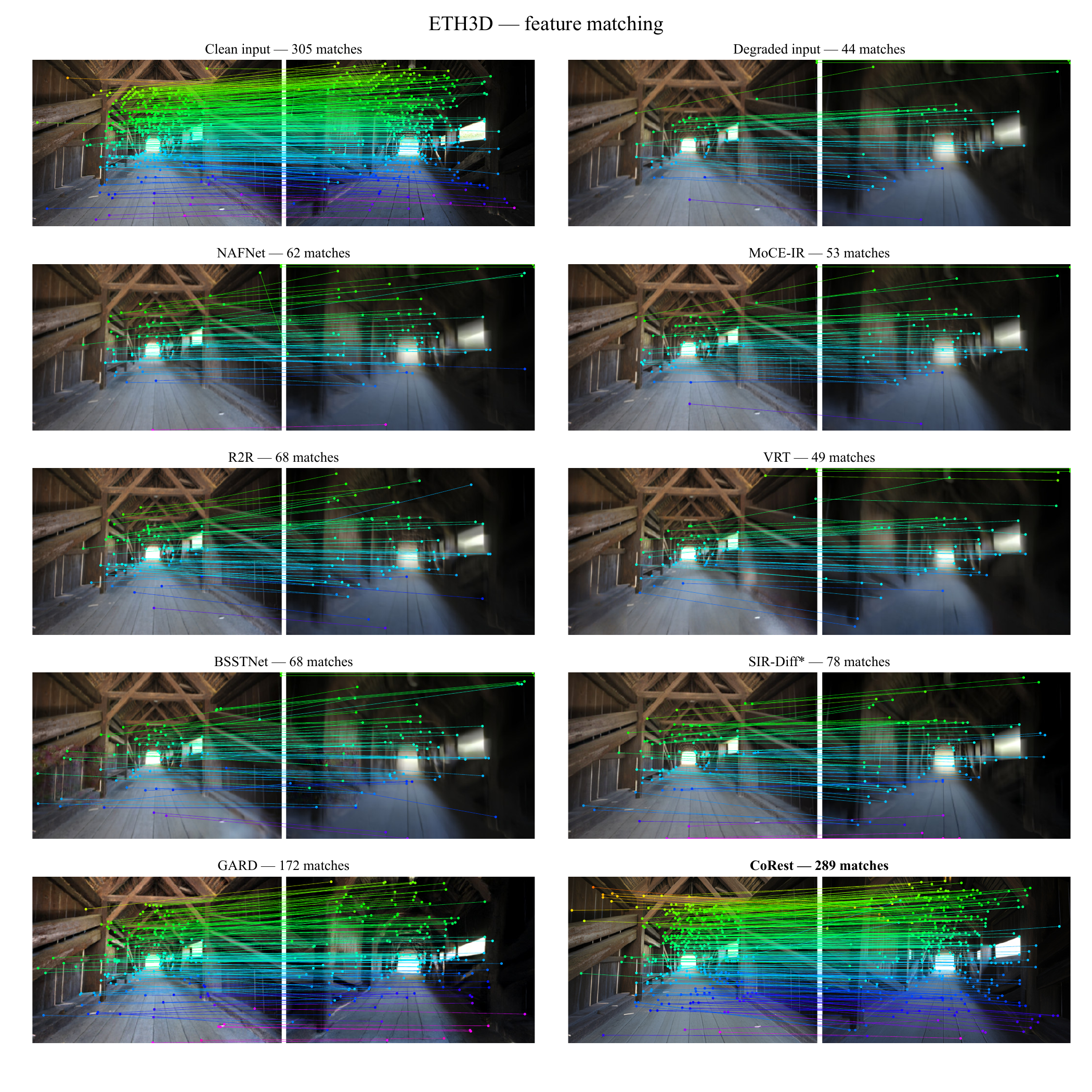}
\caption{\textbf{Feature matching on ETH3D.} One selected image pair at 50\% degraded views, held fixed across all methods. Panels are ordered from left to right and top to bottom and show all OmniGlue matches accepted at its native confidence threshold of 0.001, with counts above each panel. Colors distinguish correspondences by location, not correctness. Clean-input matches provide a reference. \paper uses no VGGT at inference; $^{*}$ denotes our SIR-Diff reproduction.}
\label{fig:supp-matching-visual-eth3d}
\end{figure*}

\Cref{fig:supp-matching-visual-dl3dv,fig:supp-matching-visual-eth3d} show one selected image pair from each dataset at 50\% degraded views, with all seven baselines and \paper evaluated on the same pair. Each panel draws every accepted correspondence and reports its count. In these examples, \paper recovers matches across scene regions that have sparse matching support in the degraded inputs, bringing the counts closer to those of the clean inputs. Line colors distinguish correspondences by image location.

\section{Additional Motion-Blur Ablations}
\label{sec:supp-motionblur-ablations}

\begin{table}[tp]
\centering\small
\setlength{\tabcolsep}{3pt}
\caption{\textbf{Training and inference ablations on DL3DV.} For motion blur, unguided LoRA adapts self-attention alone (Attention-only) or also feed-forward layers (Attention+FFN). \paper adds geometric training to Attention+FFN, without inference-time VGGT; \paper{} + VGGT activates retrieval in the same checkpoint. Colors indicate \protect\colorbox{tablered}{first} and \protect\colorbox{tableorange}{second} within each fraction.}
\label{tab:ablate-architecture-full}
\resizebox{0.8\columnwidth}{!}{%
\begin{tabular}{clccc}
\toprule
Fraction & Configuration & PSNR$\uparrow$ & SSIM$\uparrow$ & LPIPS$\downarrow$ \\
\midrule
\multirow{4}{*}{25\%} & Attention-only & 18.71 & 0.527 & 0.370 \\
 & Attention+FFN & 19.26 & 0.543 & 0.351 \\
 & \paper{} + VGGT & \sbest{19.44} & \sbest{0.548} & \best{0.346} \\
\cmidrule(lr){2-5}
 & \paper & \best{19.45} & \best{0.549} & \sbest{0.347} \\
\midrule
\multirow{4}{*}{50\%} & Attention-only & 18.37 & 0.514 & 0.391 \\
 & Attention+FFN & 18.87 & 0.527 & 0.373 \\
 & \paper{} + VGGT & \sbest{19.02} & \sbest{0.531} & \best{0.368} \\
\cmidrule(lr){2-5}
 & \paper & \best{19.04} & \best{0.533} & \sbest{0.369} \\
\midrule
\multirow{4}{*}{75\%} & Attention-only & 18.17 & 0.509 & 0.420 \\
 & Attention+FFN & 18.71 & 0.524 & 0.401 \\
 & \paper{} + VGGT & \sbest{18.88} & \sbest{0.528} & \best{0.396} \\
\cmidrule(lr){2-5}
 & \paper & \best{18.90} & \best{0.529} & \sbest{0.397} \\
\bottomrule
\end{tabular}%
}
\end{table}

\begin{table}[tp]
\centering\small
\setlength{\tabcolsep}{3pt}
\caption{\textbf{Reference selection, order, and reuse.} \paper on DL3DV motion blur. All rows use the same checkpoint without VGGT. Reuse marks whether restored outputs are eligible as references ($\checkmark$: yes; $\times$: no; --: not applicable to wrong-scene references). Colors indicate \protect\colorbox{tablered}{first} and \protect\colorbox{tableorange}{second} place within each fraction.}
\label{tab:ablate-selection-full}
\resizebox{\columnwidth}{!}{%
\begin{tabular}{clcccc}
\toprule
Fraction & Reference input & Reuse & PSNR$\uparrow$ & SSIM$\uparrow$ & LPIPS$\downarrow$ \\
\midrule
\multirow{5}{*}{25\%} & Wrong scene & -- & 17.26 & 0.474 & 0.558 \\
 & Random selection & $\checkmark$ & 18.72 & 0.520 & 0.404 \\
 & Shuffled order & $\checkmark$ & 19.42 & 0.548 & 0.347 \\
 & Matching-based selection & $\times$ & \sbest{19.42} & \sbest{0.548} & \best{0.345} \\
\cmidrule(lr){2-6}
 & Matching-based selection (ours) & $\checkmark$ & \best{19.45} & \best{0.549} & \sbest{0.347} \\
\midrule
\multirow{5}{*}{50\%} & Wrong scene & -- & 17.08 & 0.467 & 0.565 \\
 & Random selection & $\checkmark$ & 18.39 & 0.507 & 0.429 \\
 & Shuffled order & $\checkmark$ & \sbest{19.01} & \sbest{0.531} & 0.370 \\
 & Matching-based selection & $\times$ & 18.93 & 0.528 & \best{0.367} \\
\cmidrule(lr){2-6}
 & Matching-based selection (ours) & $\checkmark$ & \best{19.04} & \best{0.533} & \sbest{0.369} \\
\midrule
\multirow{5}{*}{75\%} & Wrong scene & -- & 17.08 & 0.465 & 0.566 \\
 & Random selection & $\checkmark$ & 18.41 & 0.509 & 0.451 \\
 & Shuffled order & $\checkmark$ & \best{18.90} & \sbest{0.529} & \sbest{0.397} \\
 & Matching-based selection & $\times$ & 18.70 & 0.521 & \best{0.389} \\
\cmidrule(lr){2-6}
 & Matching-based selection (ours) & $\checkmark$ & \sbest{18.90} & \best{0.529} & 0.397 \\
\bottomrule
\end{tabular}%
}
\end{table}

\Cref{tab:ablate-architecture-full,tab:ablate-selection-full} extend the main-paper ablations to all three degraded-view fractions on DL3DV. Extending unguided LoRA from attention to attention and feed-forward layers reduces LPIPS by 0.0187--0.0195. Geometrically guided training further reduces LPIPS by 0.0033--0.0041 when evaluated without inference-time VGGT. The \paper{} + VGGT rows enable the retrieval branch in the same checkpoint, with retrieval dropout disabled and the reference-selection policy unchanged. On DL3DV, this changes PSNR by less than 0.022 dB, SSIM by less than 0.0015, and LPIPS by less than 0.0016. Across all three datasets and fractions, the corresponding absolute changes remain below 0.044 dB, 0.0018, and 0.0027. Their direction varies by dataset and metric, indicating limited dependence on inference-time retrieval.

For reference selection, random references increase LPIPS by 0.0537--0.0600 relative to matching-based selection, while wrong-scene references increase it by 0.1692--0.2116. Shuffling the selected references changes LPIPS by at most 0.0013. Across fractions, reference relevance matters more than the order of a fixed reference set. Reuse is evaluated with the same VGGT-trained checkpoint without inference-time VGGT. The no-reuse policy keeps the reference pool at its original input values and does not recompute matches using generated outputs. Already processed views remain eligible in their original degraded form; only their generated restorations are excluded. Enabling reuse improves PSNR by 0.027--0.201 dB and SSIM by 0.0012--0.0086 across the three fractions, while increasing LPIPS by 0.0016--0.0079. The PSNR and SSIM gains grow as more views are degraded, but the LPIPS tradeoff persists. Wrong-scene inputs use fixed foreign clean references, so restored-reference reuse is not applicable to that row.

\section{Brightness Restoration}
\label{sec:supp-brightness}

We evaluate brightness restoration for both synthetic underexposure (darkening) and overexposure (brightening).
This experiment uses a separately trained brightness checkpoint; it does not test the motion-blur checkpoint on an unseen degradation.
The brightness checkpoint is trained for 1,000 steps on Hypersim and TartanGround with four references and rank-16 LoRA, replacing the target motion-blur transform with brightness augmentation.
Training and test generation use \texttt{ColorJitter} with brightness parameter 2, sampling a multiplicative factor uniformly from $[0,3]$. Factors below one darken the image, whereas factors above one brighten it and can clip highlights. This models brightness-induced exposure degradation in RGB images.
\paper uses the brightness-trained LoRA and reference conditioning without VGGT at inference.

\begin{table*}[tp]
\centering
\small
\setlength{\tabcolsep}{4pt}
\caption{\textbf{Brightness restoration and Exposure-slot comparison.} Targets include synthetic underexposure and overexposure. Six Exposure-slot checkpoints are evaluated separately with single-image inputs. \paper uses a separately trained brightness checkpoint with four references. \paper omits VGGT at inference. All methods share scored targets. Fractions denote degraded-view proportions. Colors indicate \protect\colorbox{tablered}{first} and \protect\colorbox{tableorange}{second} place per dataset and fraction.}
\label{tab:supp-brightness}
\resizebox{0.95\textwidth}{!}{%
\begin{tabular}{clccccccccc}
\toprule
Fraction & Configuration & \multicolumn{3}{c}{DL3DV} & \multicolumn{3}{c}{ScanNet++} & \multicolumn{3}{c}{ETH3D} \\
\cmidrule(lr){3-5}\cmidrule(lr){6-8}\cmidrule(lr){9-11}
& & PSNR $\uparrow$ & SSIM $\uparrow$ & LPIPS $\downarrow$ & PSNR $\uparrow$ & SSIM $\uparrow$ & LPIPS $\downarrow$ & PSNR $\uparrow$ & SSIM $\uparrow$ & LPIPS $\downarrow$ \\
\midrule
\multirow{7}{*}{25\%} & Exposure-slot (MSEC L2) & \sbest{18.45} & 0.783 & \sbest{0.254} & \sbest{17.33} & 0.847 & \sbest{0.352} & \sbest{16.26} & 0.701 & 0.264 \\
 & Exposure-slot (MSEC L3) & 18.05 & 0.779 & 0.256 & 16.51 & 0.840 & 0.356 & 15.92 & 0.694 & 0.265 \\
 & Exposure-slot (SICE L2) & 16.02 & 0.731 & 0.258 & 15.79 & 0.824 & 0.361 & 15.27 & 0.661 & 0.257 \\
 & Exposure-slot (SICE L3) & 15.94 & 0.743 & 0.280 & 15.93 & 0.825 & 0.360 & 15.14 & 0.695 & 0.272 \\
 & Exposure-slot (LCDP L2) & 14.57 & 0.768 & 0.272 & 14.73 & 0.858 & 0.366 & 13.70 & 0.736 & \sbest{0.255} \\
 & Exposure-slot (LCDP L3) & 16.00 & \sbest{0.785} & 0.271 & 15.45 & \sbest{0.865} & 0.361 & 15.55 & \sbest{0.743} & 0.259 \\
\cmidrule(l){2-11}
 & \paper & \best{25.40} & \best{0.840} & \best{0.173} & \best{21.30} & \best{0.902} & \best{0.351} & \best{23.87} & \best{0.818} & \best{0.181} \\
\midrule
\multirow{7}{*}{50\%} & Exposure-slot (MSEC L2) & \sbest{18.07} & 0.769 & 0.270 & \sbest{17.33} & 0.845 & \best{0.339} & 17.97 & 0.794 & 0.192 \\
 & Exposure-slot (MSEC L3) & 17.51 & 0.765 & 0.272 & 16.93 & 0.843 & \sbest{0.342} & \sbest{18.34} & \sbest{0.796} & \sbest{0.178} \\
 & Exposure-slot (SICE L2) & 16.48 & 0.741 & \sbest{0.265} & 15.28 & 0.803 & 0.352 & 16.01 & 0.728 & 0.189 \\
 & Exposure-slot (SICE L3) & 16.34 & 0.747 & 0.290 & 15.51 & 0.814 & 0.351 & 15.87 & 0.727 & 0.199 \\
 & Exposure-slot (LCDP L2) & 14.29 & 0.761 & 0.282 & 14.99 & 0.861 & 0.353 & 14.53 & 0.779 & 0.199 \\
 & Exposure-slot (LCDP L3) & 15.79 & \sbest{0.778} & 0.282 & 15.62 & \sbest{0.866} & 0.348 & 16.34 & 0.786 & 0.209 \\
\cmidrule(l){2-11}
 & \paper & \best{24.80} & \best{0.830} & \best{0.185} & \best{21.02} & \best{0.898} & 0.349 & \best{24.57} & \best{0.857} & \best{0.139} \\
\midrule
\multirow{7}{*}{75\%} & Exposure-slot (MSEC L2) & \sbest{18.30} & 0.777 & 0.256 & \sbest{17.42} & 0.850 & \best{0.340} & 17.34 & \sbest{0.785} & 0.215 \\
 & Exposure-slot (MSEC L3) & 17.76 & 0.773 & 0.258 & 16.87 & 0.846 & \sbest{0.346} & \sbest{17.38} & 0.782 & \sbest{0.206} \\
 & Exposure-slot (SICE L2) & 16.37 & 0.739 & \sbest{0.253} & 14.89 & 0.792 & 0.362 & 15.90 & 0.720 & 0.212 \\
 & Exposure-slot (SICE L3) & 16.24 & 0.750 & 0.274 & 15.30 & 0.807 & 0.358 & 15.73 & 0.728 & 0.225 \\
 & Exposure-slot (LCDP L2) & 14.69 & 0.772 & 0.268 & 15.02 & 0.858 & 0.356 & 14.03 & 0.763 & 0.218 \\
 & Exposure-slot (LCDP L3) & 16.10 & \sbest{0.788} & 0.270 & 15.60 & \sbest{0.861} & 0.352 & 16.15 & 0.772 & 0.226 \\
\cmidrule(l){2-11}
 & \paper & \best{23.99} & \best{0.832} & \best{0.188} & \best{20.71} & \best{0.896} & 0.353 & \best{23.09} & \best{0.835} & \best{0.160} \\
\bottomrule
\end{tabular}
}
\end{table*}

\Cref{tab:supp-brightness} reports the completed results on all three datasets, keeping the degraded-view fractions separate.
We use the same original-GT-resolution evaluation as in the main experiments and average only the manifest-selected degraded targets.
We compare against Exposure-slot~\cite{jung2025exposure}, evaluating its six MSEC/SICE/LCDP level-2/3 checkpoints separately, without selecting a checkpoint per test image using ground truth.
Exposure-slot receives a single image, whereas \paper uses four same-scene references; the comparison shares targets and metrics.
\paper exceeds all six Exposure-slot checkpoints in PSNR and SSIM across the nine conditions, and achieves lower LPIPS throughout DL3DV and ETH3D.
\Cref{fig:supp-brightness-1,fig:supp-brightness-2,fig:supp-brightness-3,fig:supp-brightness-4} show eight selected brightness-restoration targets per dataset.

\section{Mixed-Degradation Restoration}
\label{sec:supp-mix}

The mix setting combines motion blur with brightness degradation, including both underexposure and overexposure. For each degraded target, \texttt{MixTransform} randomly selects one or both transformations; when both are selected, their order is random. Thus, the test set includes motion blur alone, brightness alteration alone, and their composition.
We use a separate checkpoint trained with this mixed-degradation transform and report the three degraded-view fractions separately; the fractions specify how many views are degraded, not the mixture of degradation types.
\Cref{tab:supp-mix} compares MoCE-IR~\cite{zamfir2025complexity}, R2R~\cite{wang2026r2r}, and \paper.
MoCE-IR uses its five-degradation checkpoint, and R2R uses its five-degradation finetuned checkpoint with automatic retrieval and no oracle degradation label.
Both baselines restore one image at a time, whereas \paper conditions on four same-scene references.
All methods share the manifest-selected targets and the original-GT-resolution evaluation protocol, but differ in their input context.
We report PSNR, SSIM, and LPIPS on all three datasets.

\suppressfloats[t]
\begin{table*}[tp]
\centering\small
\setlength{\tabcolsep}{4pt}
\caption{\textbf{Mixed-degradation restoration.} Targets receive motion blur, brightness alteration (under- or overexposure), or both in random order. Fractions denote degraded-view proportions. MoCE-IR and R2R use single-image inputs; \paper uses four same-scene references and a separately trained mixed-degradation checkpoint, without inference-time VGGT. Colors indicate \protect\colorbox{tablered}{first} and \protect\colorbox{tableorange}{second} place among three methods per dataset and fraction.}
\label{tab:supp-mix}
\resizebox{0.8\textwidth}{!}{%
\begin{tabular}{clccccccccc}
\toprule
Fraction & Configuration & \multicolumn{3}{c}{DL3DV} & \multicolumn{3}{c}{ScanNet++} & \multicolumn{3}{c}{ETH3D} \\
\cmidrule(lr){3-5}\cmidrule(lr){6-8}\cmidrule(lr){9-11}
& & PSNR $\uparrow$ & SSIM $\uparrow$ & LPIPS $\downarrow$ & PSNR $\uparrow$ & SSIM $\uparrow$ & LPIPS $\downarrow$ & PSNR $\uparrow$ & SSIM $\uparrow$ & LPIPS $\downarrow$ \\
\midrule
\multirow{3}{*}{25\%} & MoCE-IR & \sbest{15.23} & \sbest{0.626} & \sbest{0.436} & \sbest{16.52} & 0.814 & \best{0.407} & \sbest{13.50} & \sbest{0.614} & \sbest{0.427} \\
 & R2R & 14.96 & 0.617 & 0.441 & 16.43 & \sbest{0.816} & \sbest{0.410} & 12.90 & 0.602 & 0.435 \\
\cmidrule(l){2-11}
 & \paper & \best{20.71} & \best{0.635} & \best{0.304} & \best{18.79} & \best{0.830} & 0.439 & \best{21.67} & \best{0.710} & \best{0.264} \\
\midrule
\multirow{3}{*}{50\%} & MoCE-IR & \sbest{15.14} & \sbest{0.631} & \sbest{0.433} & \sbest{16.43} & 0.809 & \best{0.419} & \sbest{17.28} & \sbest{0.709} & \sbest{0.387} \\
 & R2R & 14.92 & 0.622 & 0.436 & 16.27 & \sbest{0.812} & \sbest{0.420} & 17.09 & 0.689 & 0.390 \\
\cmidrule(l){2-11}
 & \paper & \best{20.71} & \best{0.640} & \best{0.307} & \best{18.64} & \best{0.822} & 0.445 & \best{21.49} & \best{0.724} & \best{0.267} \\
\midrule
\multirow{3}{*}{75\%} & MoCE-IR & \sbest{14.94} & \sbest{0.612} & \sbest{0.443} & \sbest{16.52} & 0.805 & \best{0.414} & \sbest{16.52} & \sbest{0.687} & \sbest{0.381} \\
 & R2R & 14.79 & 0.605 & 0.448 & 16.35 & \sbest{0.807} & \sbest{0.417} & 16.20 & 0.680 & 0.388 \\
\cmidrule(l){2-11}
 & \paper & \best{19.87} & \best{0.616} & \best{0.335} & \best{18.37} & \best{0.818} & 0.453 & \best{21.12} & \best{0.706} & \best{0.293} \\
\bottomrule
\end{tabular}}
\end{table*}

\paper improves PSNR and SSIM over MoCE-IR and R2R in all nine dataset--fraction conditions.
It also reduces LPIPS on DL3DV and ETH3D.

\begin{table*}[tp]
\centering\small
\setlength{\tabcolsep}{5pt}
\caption{\textbf{Novel-view synthesis from mixed-degradation observations on DL3DV.} Mix combines motion blur and brightness alteration (under- or overexposure); a degraded view may receive one or both. Fractions denote degraded context views. DA3 reconstructs each scene from clean, degraded, or restored inputs; all six metrics score held-out rendered views. \paper uses the mixed-degradation checkpoint without inference-time VGGT. DreamSim is $100(1-\mathrm{distance})$. Clean and degraded inputs are unranked references. Colors indicate \protect\colorbox{tablered}{first} and \protect\colorbox{tableorange}{second} place among the three restoration methods within each fraction.}
\label{tab:supp-mix-nvs}
\begin{tabular}{clcccccc}
\toprule
Fraction & Configuration & PSNR $\uparrow$ & SSIM $\uparrow$ & LPIPS $\downarrow$ & DreamSim $\uparrow$ & NIQE $\downarrow$ & MUSIQ $\uparrow$ \\
\midrule
\multirow{5}{*}{25\%} & Clean input & 19.87 & 0.580 & 0.279 & 92.40 & 3.471 & 60.64 \\
 & Degraded input & 19.00 & 0.561 & 0.305 & 89.86 & 3.415 & 57.55 \\
\cmidrule(l){2-8}
 & MoCE-IR & \sbest{18.95} & \sbest{0.560} & \sbest{0.308} & \sbest{89.64} & \sbest{3.426} & \sbest{57.61} \\
 & R2R & 18.86 & 0.558 & 0.309 & 89.44 & 3.441 & 57.27 \\
\cmidrule(l){2-8}
 & \paper & \best{19.84} & \best{0.579} & \best{0.290} & \best{91.66} & \best{3.426} & \best{59.54} \\
\midrule
\multirow{5}{*}{50\%} & Clean input & 19.87 & 0.580 & 0.279 & 92.40 & 3.471 & 60.64 \\
 & Degraded input & 17.83 & 0.528 & 0.344 & 86.19 & 3.335 & 54.25 \\
\cmidrule(l){2-8}
 & MoCE-IR & \sbest{17.88} & \sbest{0.531} & \sbest{0.333} & \sbest{87.69} & \sbest{3.384} & \sbest{55.54} \\
 & R2R & 17.75 & 0.528 & 0.339 & 86.14 & 3.386 & 55.15 \\
\cmidrule(l){2-8}
 & \paper & \best{19.08} & \best{0.532} & \best{0.321} & \best{89.34} & \best{3.338} & \best{58.89} \\
\midrule
\multirow{5}{*}{75\%} & Clean input & 19.87 & 0.580 & 0.279 & 92.40 & 3.471 & 60.64 \\
 & Degraded input & 16.44 & 0.486 & 0.384 & 83.87 & 3.300 & 49.24 \\
\cmidrule(l){2-8}
 & MoCE-IR & \sbest{16.32} & \sbest{0.491} & 0.375 & 84.78 & \sbest{3.341} & \sbest{51.56} \\
 & R2R & 16.31 & 0.490 & \sbest{0.374} & \sbest{84.83} & 3.357 & 51.45 \\
\cmidrule(l){2-8}
 & \paper & \best{18.33} & \best{0.494} & \best{0.364} & \best{86.44} & \best{3.288} & \best{56.71} \\
\bottomrule
\end{tabular}
\end{table*}

\subsection{Novel-View Synthesis}
\label{sec:supp-mix-nvs}

We evaluate whether restoring mixed-degradation observations improves novel-view synthesis (NVS) with DA3-GIANT-1.1~\cite{lin2026depthanything3} on 50 DL3DV scenes.
For each method, we replace only the degraded context views with restored outputs and retain the same original clean context.
DA3 uses 24 context views per scene to predict a Gaussian representation; eight additional views are held out for evaluation and never supplied to restoration or DA3.

DA3 processes inputs at resolution 504 without ground-truth camera conditioning.
We align predicted context cameras to calibrated context cameras using a robust Umeyama similarity transform, then map held-out cameras into the predicted scene coordinates.
The gsplat renderer uses the transformed poses and calibrated intrinsics to render at $480\times270$.
Held-out RGB targets are resized with preserved aspect ratio and center-cropped to this resolution, with the same transform applied to their intrinsics.
We evaluate the rendered images using PSNR, SSIM, LPIPS-VGG, DreamSim, NIQE, and MUSIQ, with DreamSim expressed as $100(1-\mathrm{distance})$.
Scores are equal-weight means over the 400 held-out images for each condition.
The three degraded-view fractions are reported separately.

\Cref{tab:supp-mix-nvs} compares the same three restoration methods as the mixed-degradation restoration experiment, with clean and degraded context inputs as references.
Since mix combines motion blur and brightness alterations, we use multi-degradation baselines and exclude SIR-Diff and GARD from this experiment.
\paper improves PSNR, SSIM, LPIPS, DreamSim, and MUSIQ over degraded inputs, MoCE-IR, and R2R at every fraction.
At 75\%, for example, PSNR increases from 16.44 to 18.33\,dB and LPIPS decreases from 0.384 to 0.364 relative to degraded inputs.
NIQE improves over both restoration baselines at 50\% and 75\%; relative to degraded inputs, it improves only at 75\%.
These results support improved held-out rendering on DL3DV across fidelity and perceptual metrics.

\begin{figure*}[!p]
\centering
\includegraphics[width=\textwidth]{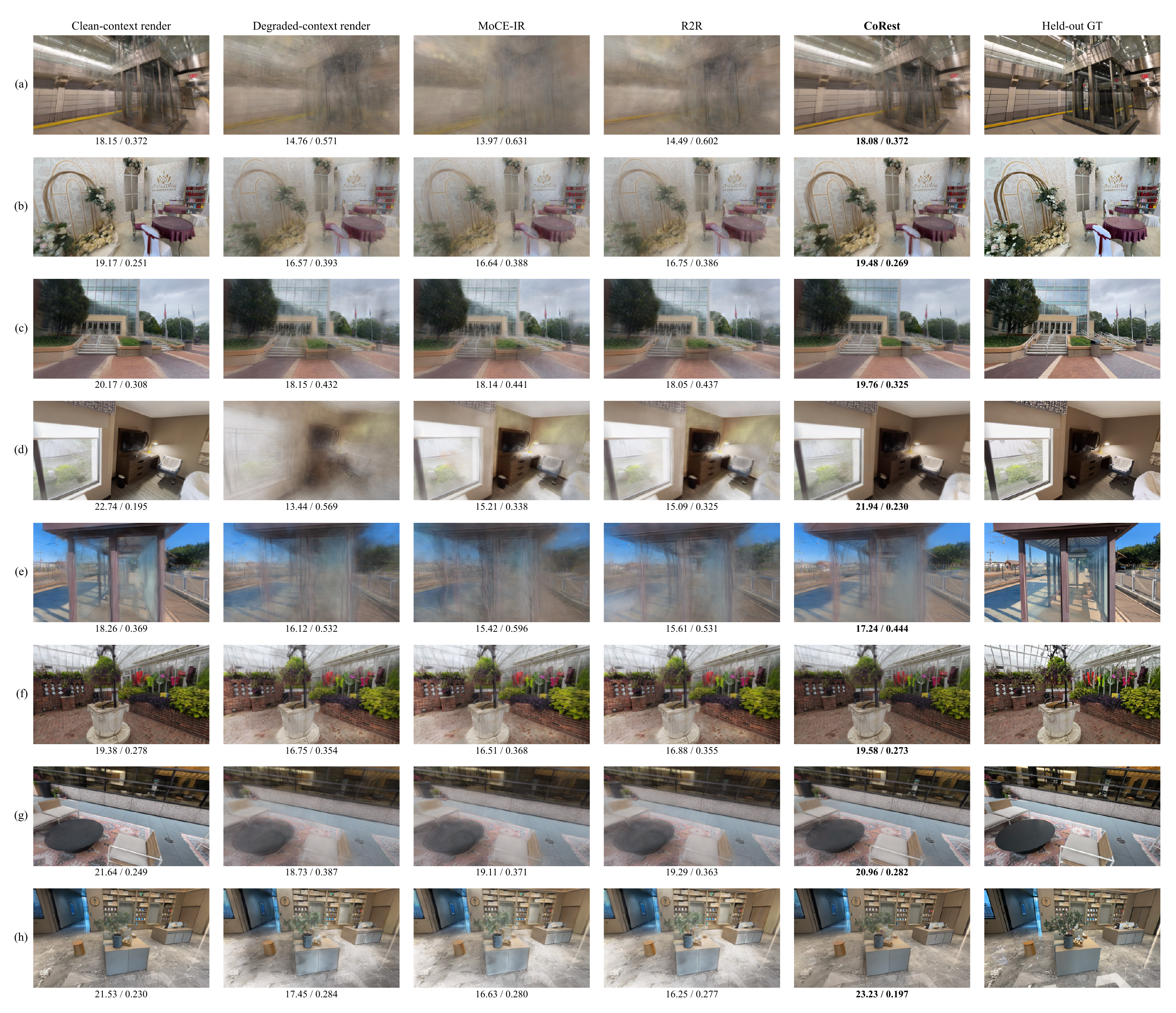}
\caption{\textbf{Novel-view synthesis from mixed-degradation observations.} Eight held-out views from different DL3DV scenes at 50\% degraded context views. Columns compare DA3 renders from clean contexts, degraded contexts, and contexts restored by MoCE-IR, R2R, or \paper, followed by the held-out GT photograph. Each row uses the same held-out camera and evaluation grid across methods. Numbers below renders are PSNR $\uparrow$ / LPIPS $\downarrow$ against the held-out GT. Clean-context renders are estimator outputs, not ground truth. \paper uses the mix-trained checkpoint without inference-time VGGT; held-out views are never supplied to restoration or DA3.}
\label{fig:supp-nvs-mix}
\end{figure*}

\Cref{fig:supp-nvs-mix} shows eight selected DL3DV scenes at 50\% degraded views. In these examples, restoring the context with \paper preserves more distinct structures and more faithful appearance in the held-out renders than degraded inputs or either baseline.

\clearpage

\clearpage

\clearpage

\clearpage

\clearpage

\clearpage
\section{Additional Visual Comparisons}
\label{sec:supp-visual}

\begin{figure*}[!p]
\centering
\includegraphics[width=\textwidth]{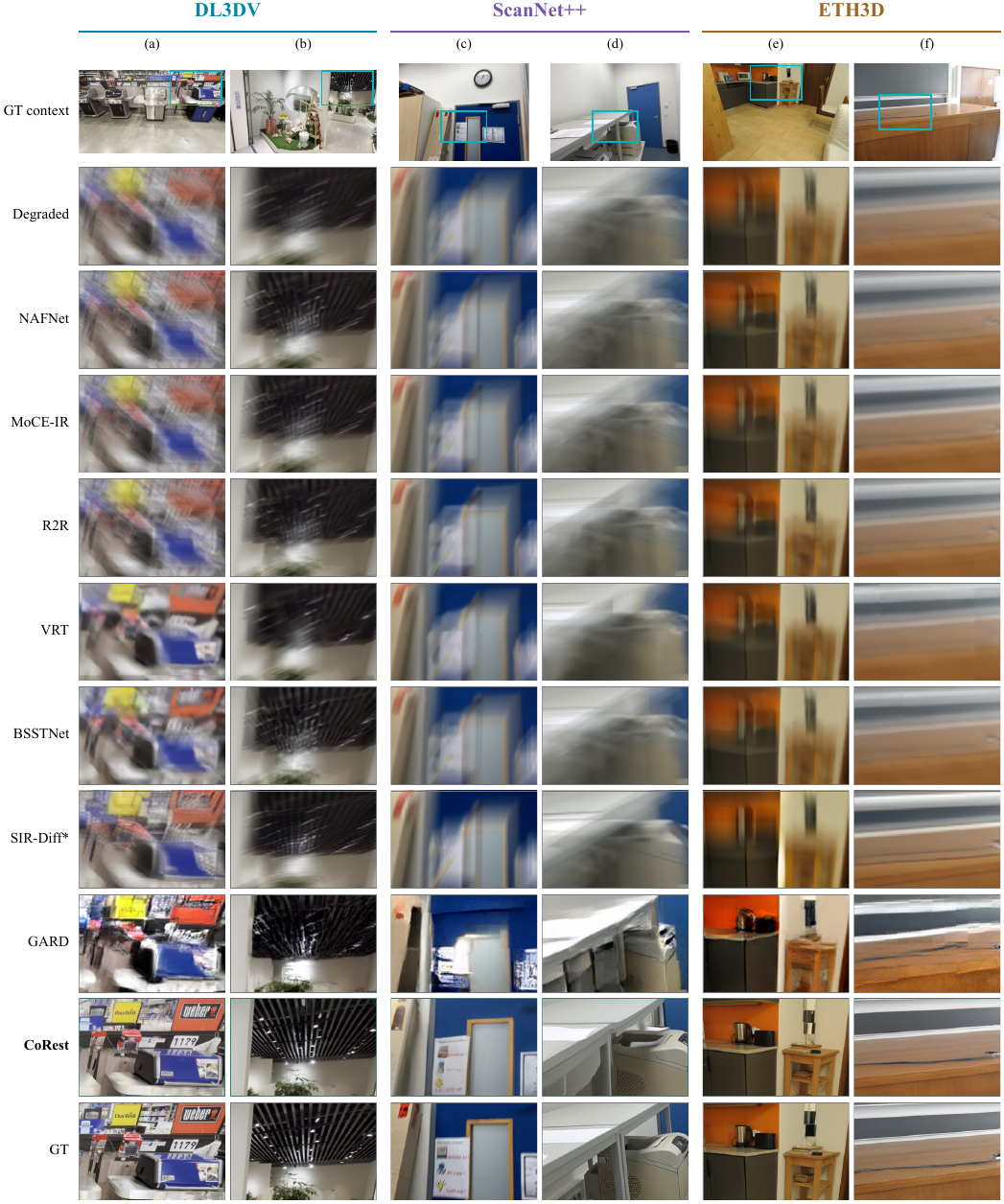}
\caption{\textbf{Motion-blur visual comparison, set 1.} Each dataset has two distinct targets at 50\% degraded views. GT contexts mark the shared crops. Rows compare seven baselines with \paper, which uses no VGGT at inference. $^{*}$ denotes our SIR-Diff reproduction.}
\label{fig:result-all}
\end{figure*}

\begin{figure*}[!p]
\centering
\includegraphics[width=\textwidth]{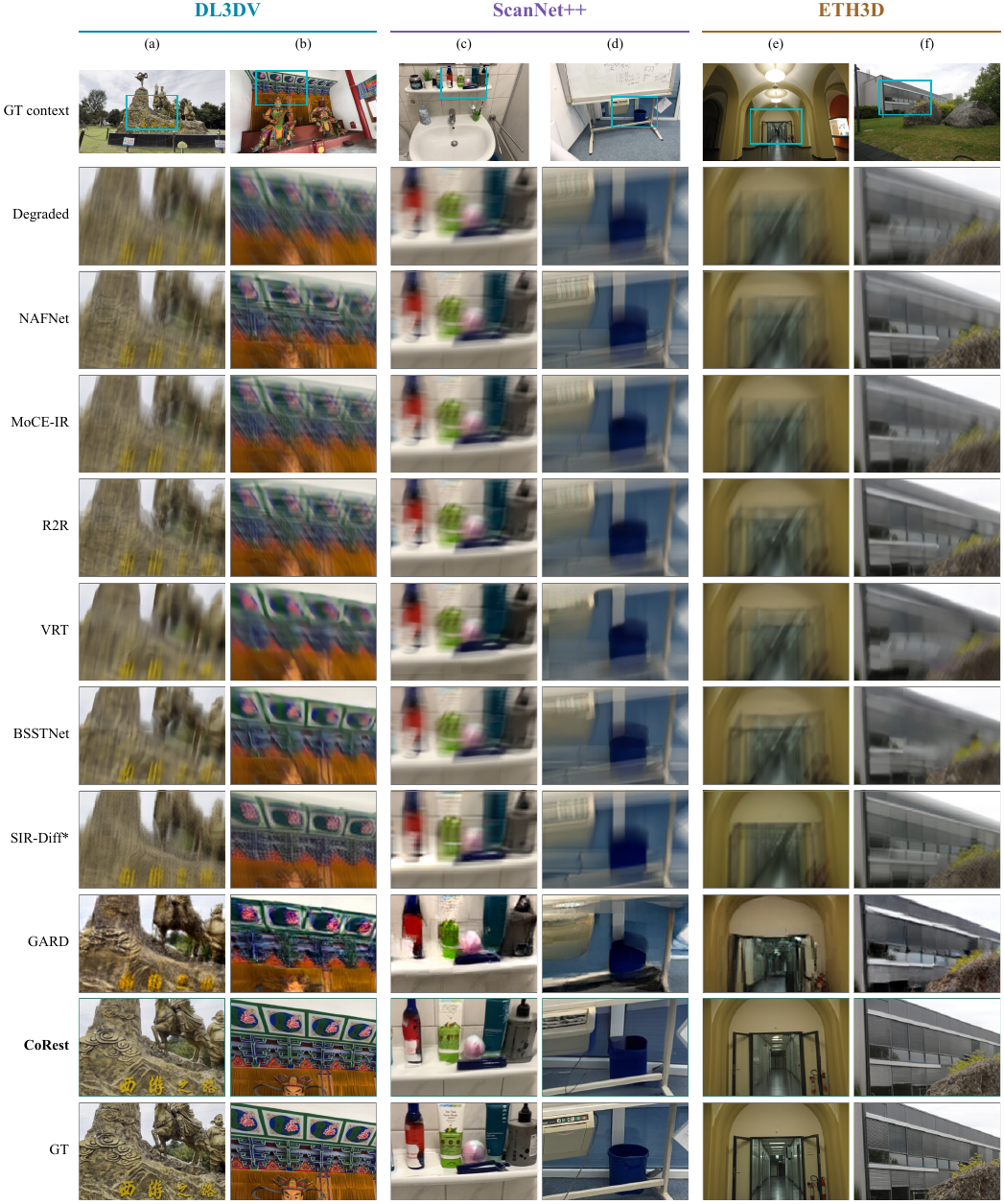}
\caption{\textbf{Motion-blur visual comparison, set 2.} Each dataset has two distinct targets at 50\% degraded views. GT contexts mark the shared crops. Rows compare seven baselines with \paper, which uses no VGGT at inference. $^{*}$ denotes our SIR-Diff reproduction.}
\label{fig:supp-motionblur-2}
\end{figure*}

\begin{figure*}[!p]
\centering
\includegraphics[width=\textwidth]{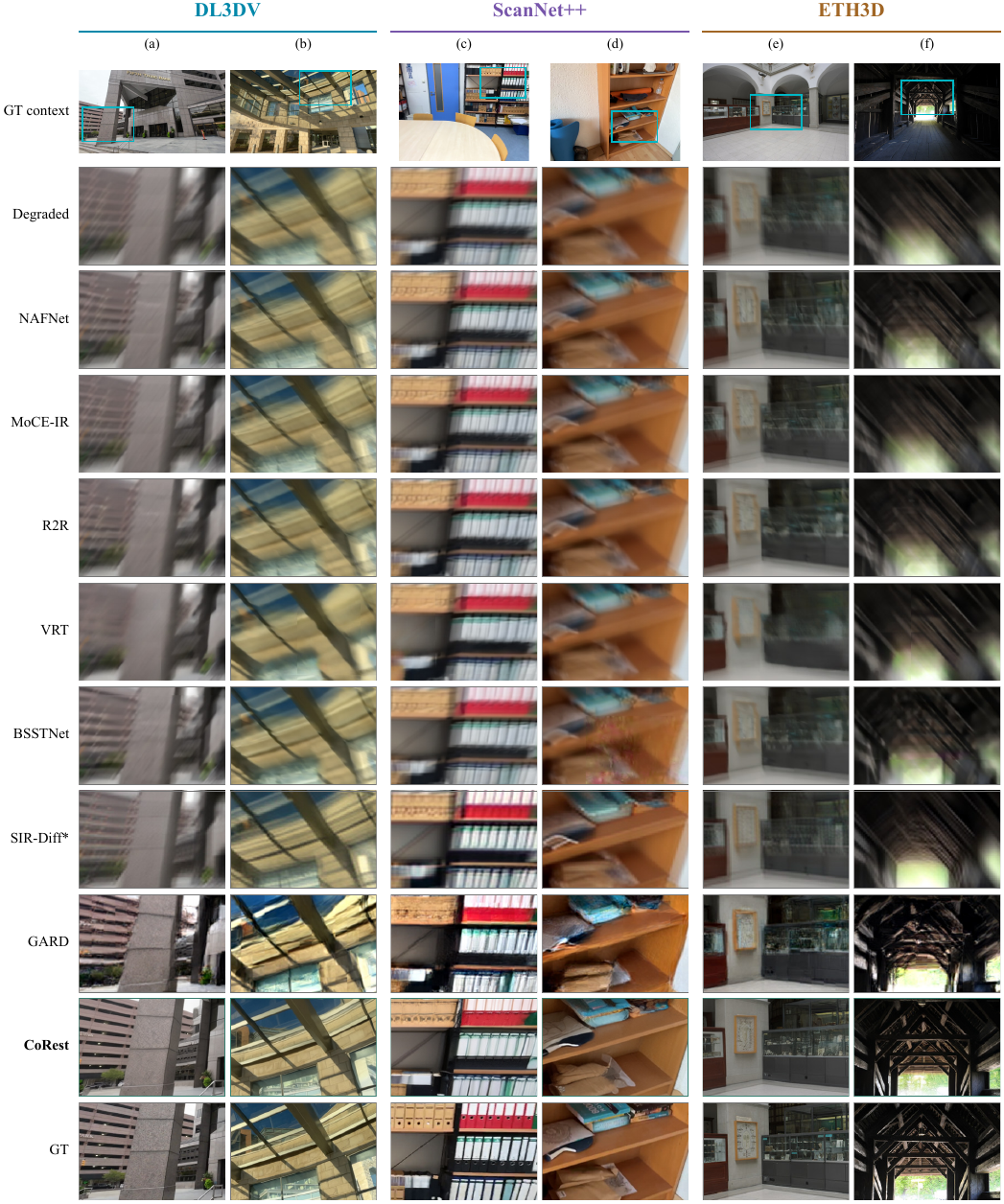}
\caption{\textbf{Motion-blur visual comparison, set 3.} Each dataset has two distinct targets at 50\% degraded views. GT contexts mark the shared crops. Rows compare seven baselines with \paper, which uses no VGGT at inference. $^{*}$ denotes our SIR-Diff reproduction.}
\label{fig:supp-motionblur-3}
\end{figure*}

\begin{figure*}[!p]
\centering
\includegraphics[width=\textwidth]{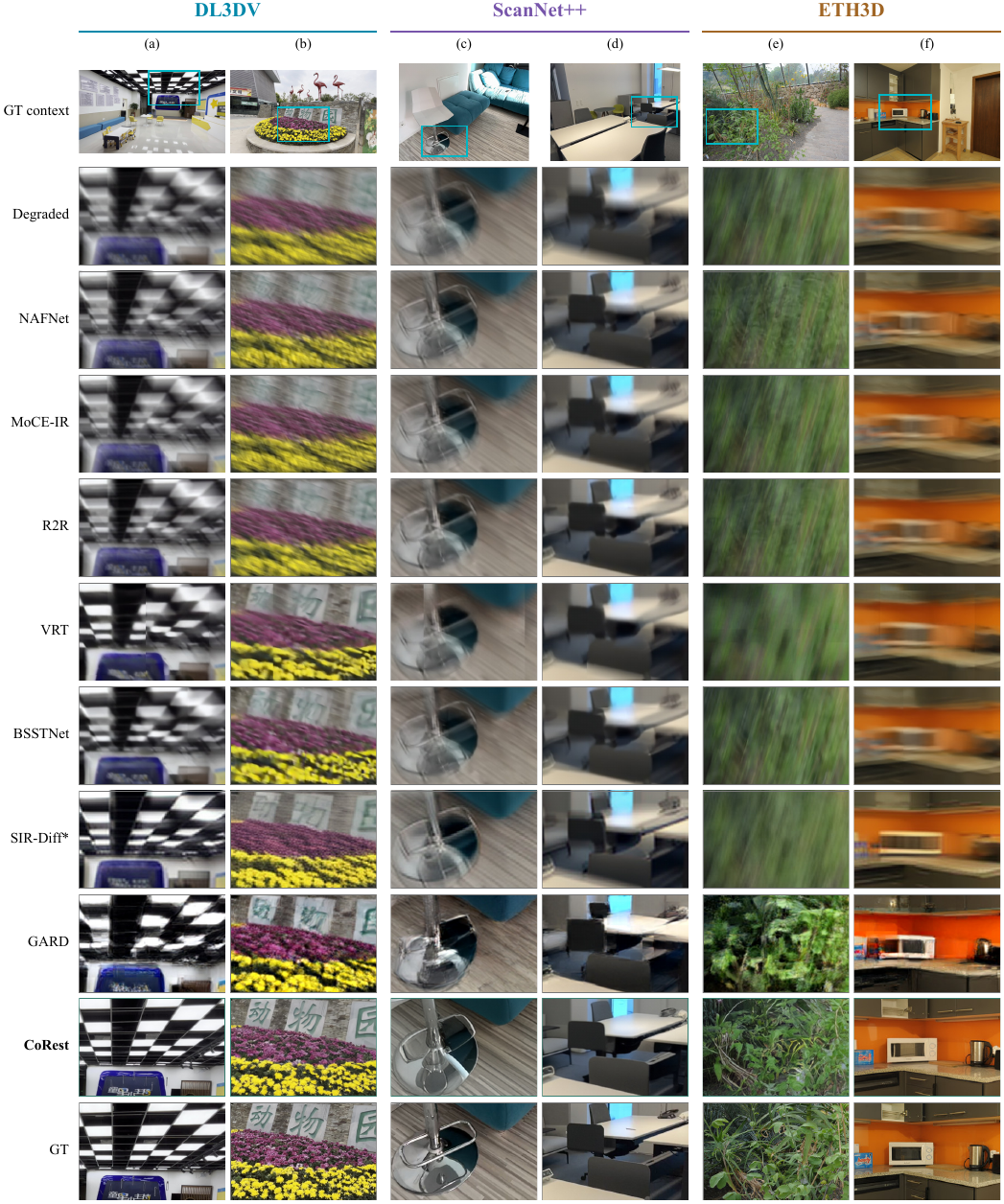}
\caption{\textbf{Motion-blur visual comparison, set 4.} Each dataset has two distinct targets at 50\% degraded views. GT contexts mark the shared crops. Rows compare seven baselines with \paper, which uses no VGGT at inference. $^{*}$ denotes our SIR-Diff reproduction.}
\label{fig:supp-motionblur-4}
\end{figure*}

\begin{figure*}[!p]
\centering
\includegraphics[width=\textwidth]{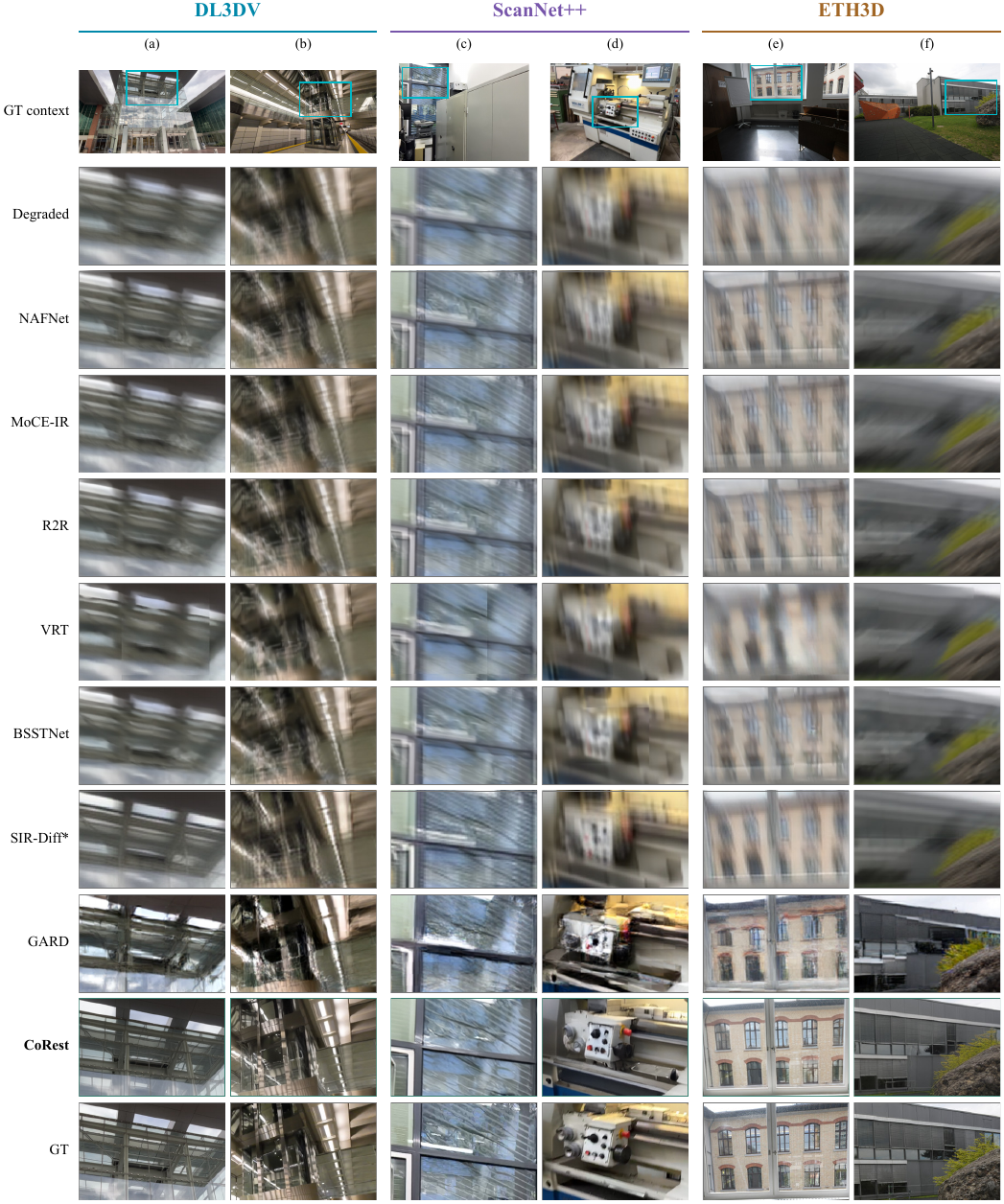}
\caption{\textbf{Motion-blur visual comparison, set 5.} Each dataset has two distinct targets at 50\% degraded views. GT contexts mark the shared crops. Rows compare seven baselines with \paper, which uses no VGGT at inference. $^{*}$ denotes our SIR-Diff reproduction.}
\label{fig:supp-motionblur-5}
\end{figure*}

\begin{figure*}[!p]
\centering
\includegraphics[width=\textwidth]{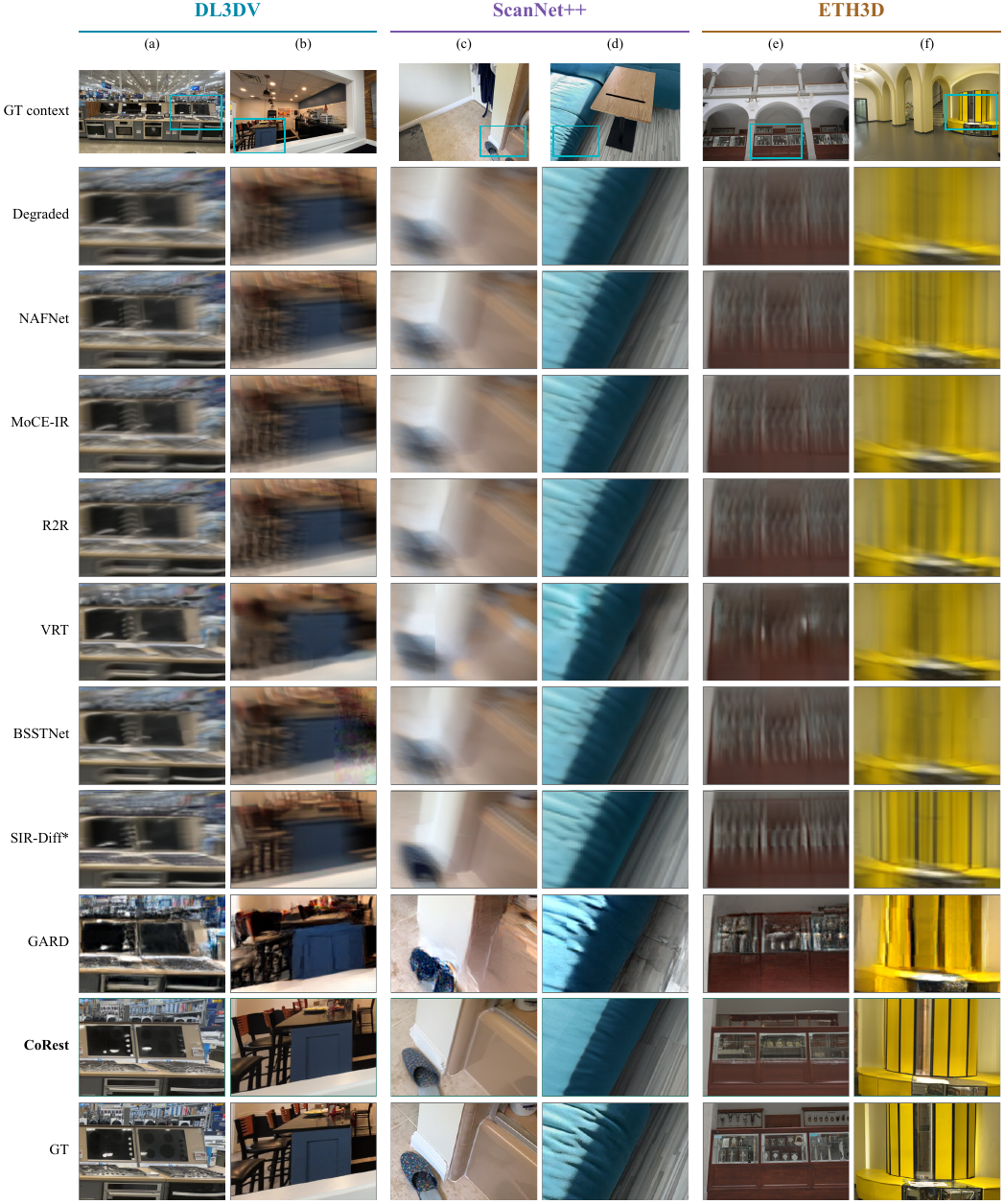}
\caption{\textbf{Motion-blur visual comparison, set 6.} Each dataset has two distinct targets at 50\% degraded views. GT contexts mark the shared crops. Rows compare seven baselines with \paper, which uses no VGGT at inference. $^{*}$ denotes our SIR-Diff reproduction.}
\label{fig:supp-motionblur-6}
\end{figure*}

\begin{figure*}[!p]
\centering
\includegraphics[width=\textwidth]{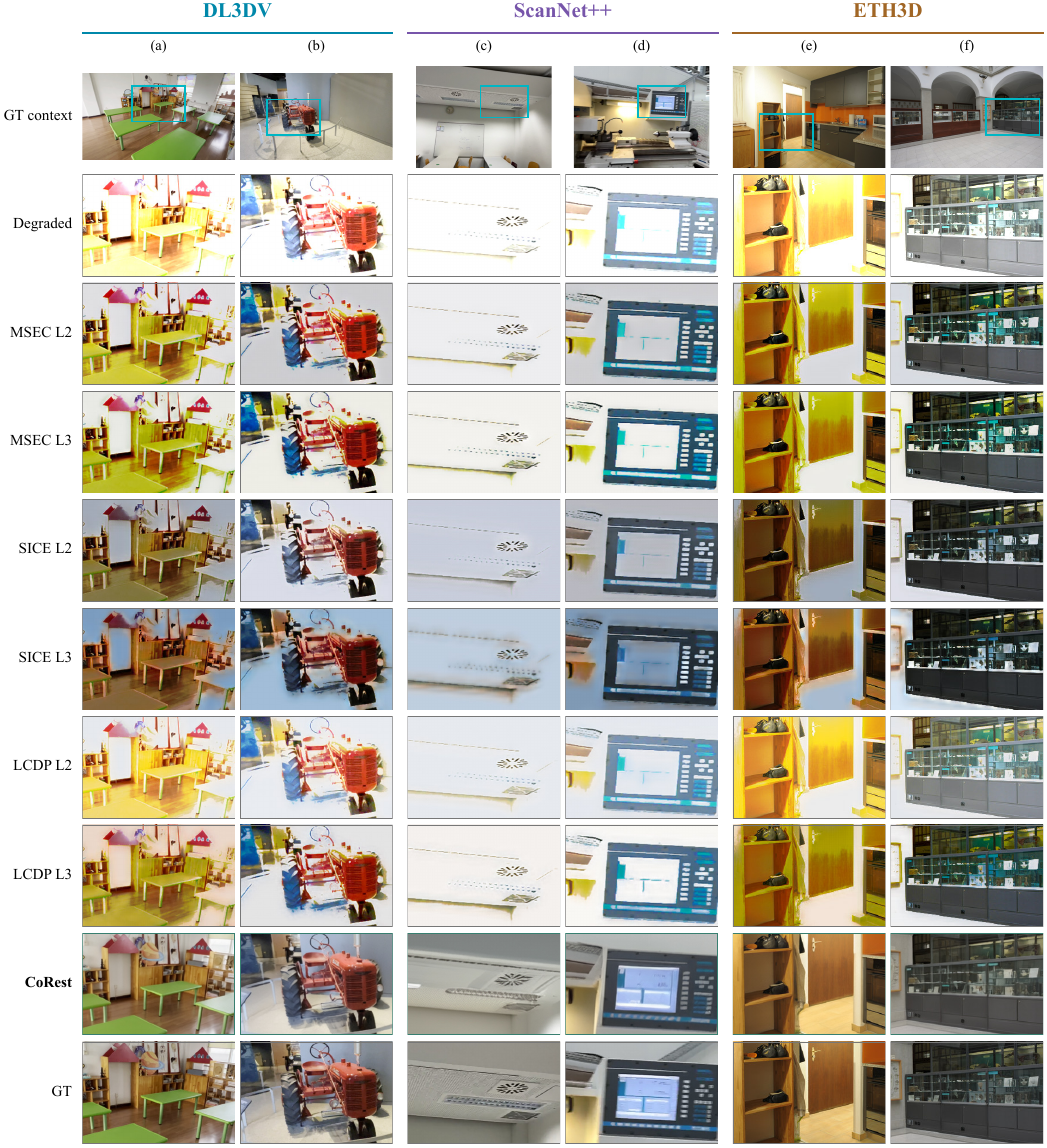}
\caption{\textbf{Brightness visual comparison, set 1.} Each dataset has two distinct targets at 50\% degraded views. GT contexts mark the shared crops. MSEC, SICE, and LCDP rows show Exposure-slot checkpoints at levels 2 and 3. \paper uses its brightness-trained checkpoint without inference-time VGGT.}
\label{fig:supp-brightness-1}
\end{figure*}

\begin{figure*}[!p]
\centering
\includegraphics[width=\textwidth]{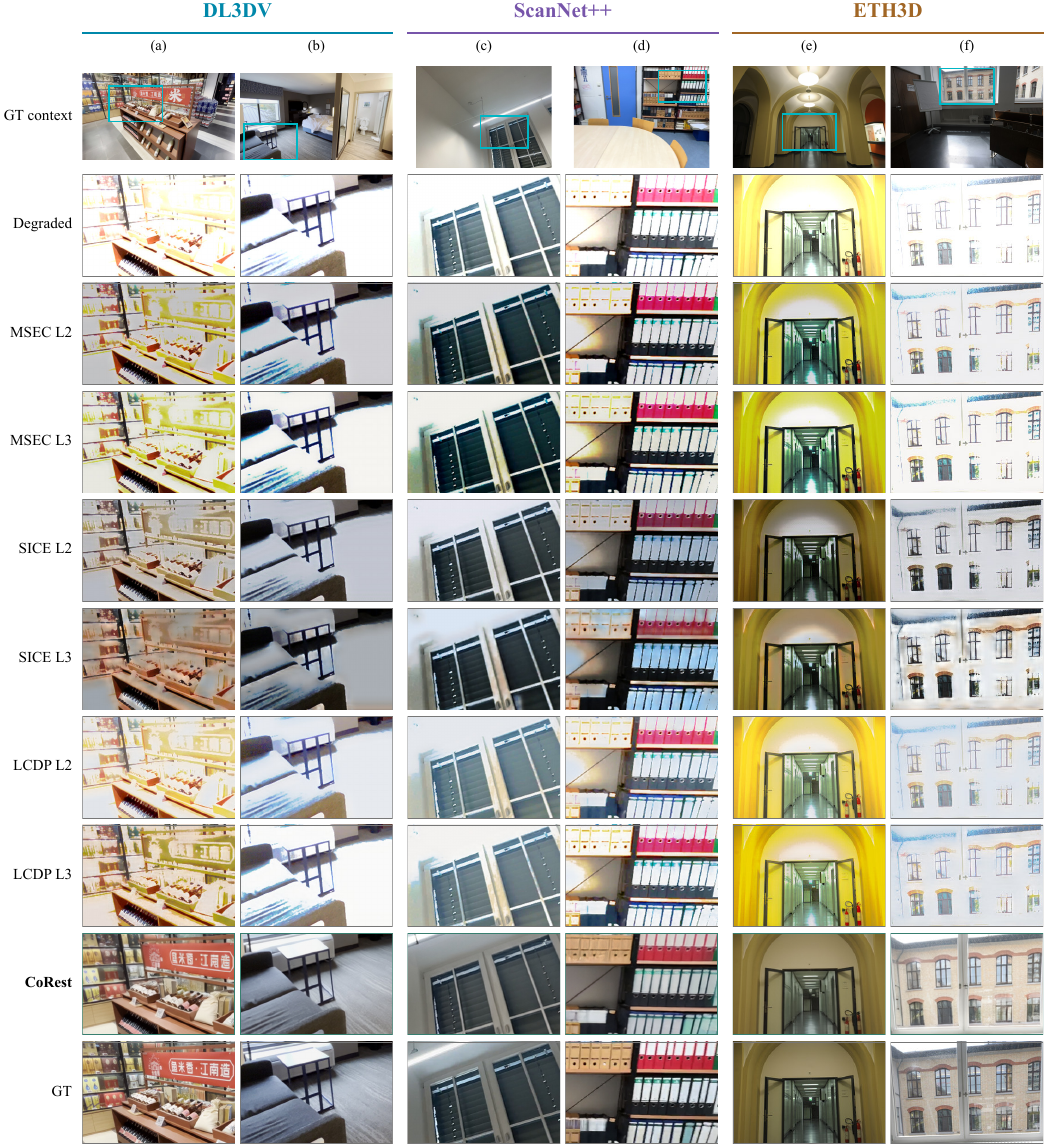}
\caption{\textbf{Brightness visual comparison, set 2.} Each dataset has two distinct targets at 50\% degraded views. GT contexts mark the shared crops. MSEC, SICE, and LCDP rows show Exposure-slot checkpoints at levels 2 and 3. \paper uses its brightness-trained checkpoint without inference-time VGGT.}
\label{fig:supp-brightness-2}
\end{figure*}

\begin{figure*}[!p]
\centering
\includegraphics[width=\textwidth]{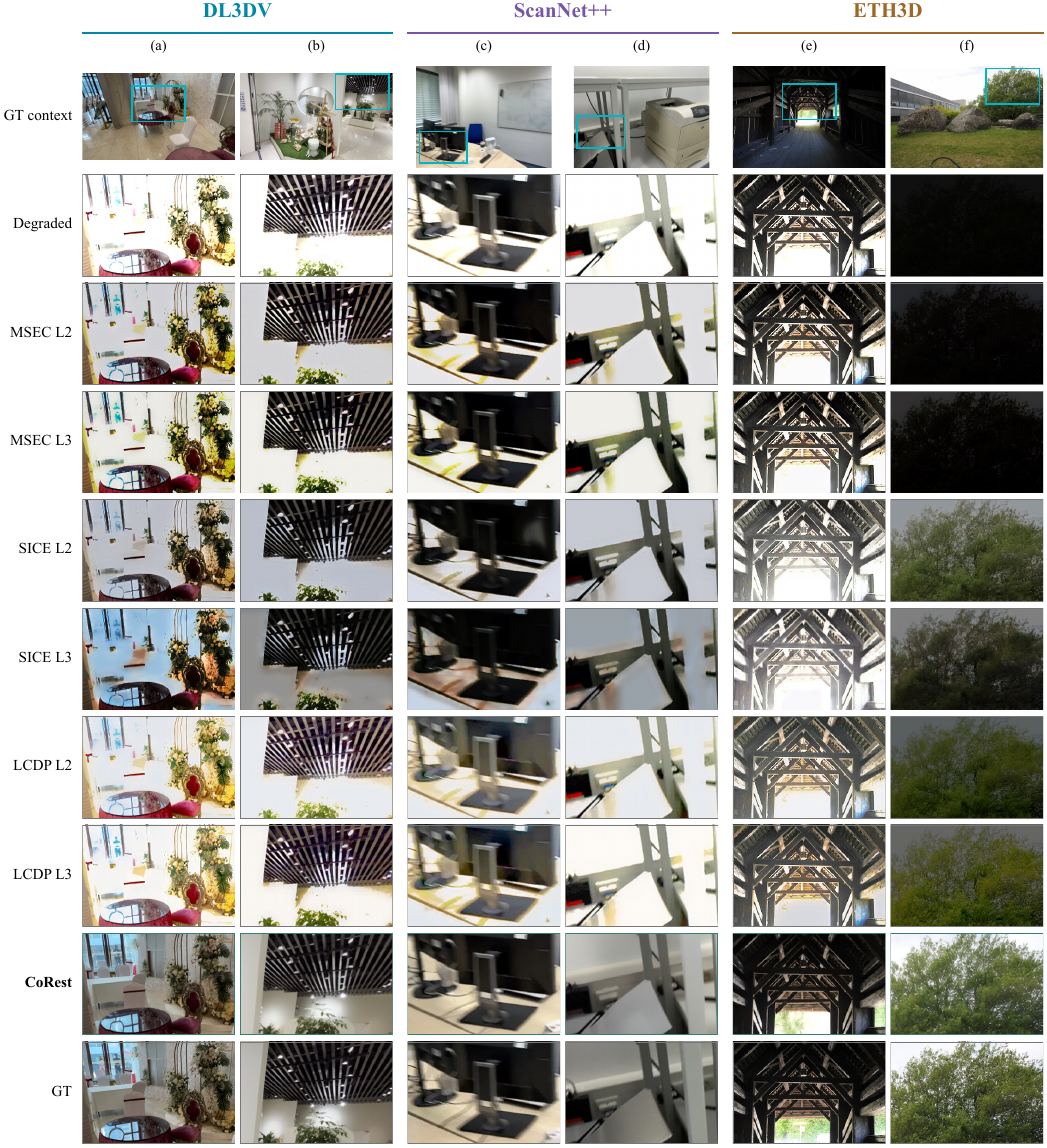}
\caption{\textbf{Brightness visual comparison, set 3.} Each dataset has two distinct targets at 50\% degraded views. GT contexts mark the shared crops. MSEC, SICE, and LCDP rows show Exposure-slot checkpoints at levels 2 and 3. \paper uses its brightness-trained checkpoint without inference-time VGGT.}
\label{fig:supp-brightness-3}
\end{figure*}

\begin{figure*}[!p]
\centering
\includegraphics[width=\textwidth]{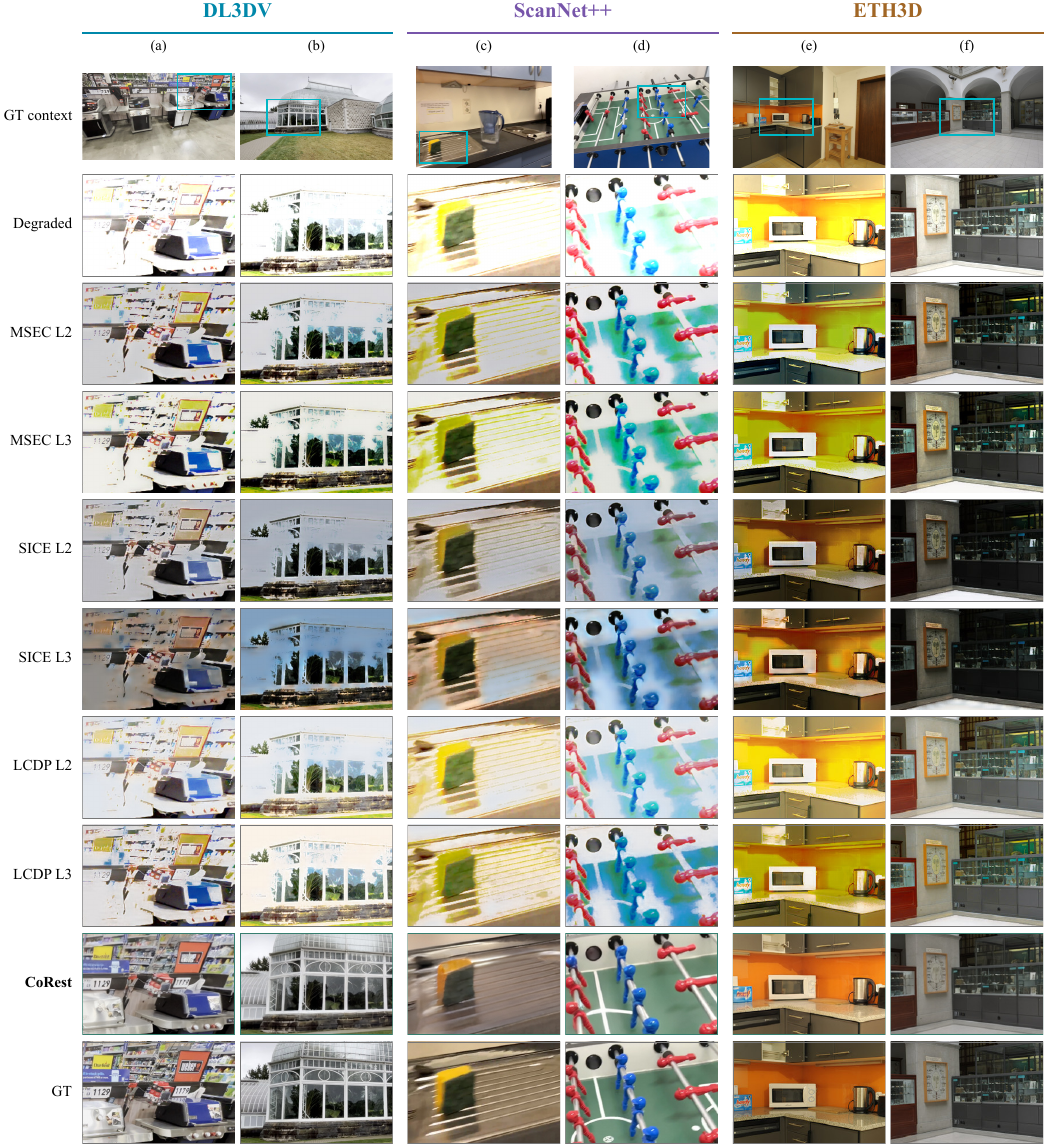}
\caption{\textbf{Brightness visual comparison, set 4.} Each dataset has two distinct targets at 50\% degraded views. GT contexts mark the shared crops. MSEC, SICE, and LCDP rows show Exposure-slot checkpoints at levels 2 and 3. \paper uses its brightness-trained checkpoint without inference-time VGGT.}
\label{fig:supp-brightness-4}
\end{figure*}

\Cref{fig:result-all,fig:supp-motionblur-2,fig:supp-motionblur-3,fig:supp-motionblur-4,fig:supp-motionblur-5,fig:supp-motionblur-6} compare motion-blur restoration, and \Cref{fig:supp-brightness-1,fig:supp-brightness-2,fig:supp-brightness-3,fig:supp-brightness-4} compare brightness restoration. Each figure shows two targets per dataset at 50\% degraded views.
The motion-blur figures contain 12 distinct targets per dataset, and the brightness figures contain eight.
These targets differ from those in the main paper's visual comparison.
Motion-blur comparisons include all seven restoration baselines; brightness comparisons include all six Exposure-slot checkpoints.
\paper always uses inference without VGGT, with a checkpoint trained for the corresponding degradation.

We select illustrative cases from diverse scenes and visually review the resulting shortlist.
These selected examples illustrate successful restoration, and quantitative tables include all evaluated targets.

Each figure follows the main paper's layout: datasets form column groups, methods form rows, and the top row shows GT contexts with marked crop regions.
Crops cover approximately 35\% of the GT image width at a 3:2 aspect ratio and are chosen from detailed regions of the GT image.
Each original prediction is resized bicubically to the native GT grid before applying identical integer crop coordinates across all methods.
All crops use the same display-resolution resampling when composing the figures.
We apply no registration, color adjustment, sharpening, or generative editing to the comparison images.

\end{document}